\documentclass[pdflatex,sn-mathphys-num]{sn-jnl}

\usepackage{graphicx}%
\usepackage{multirow}%
\usepackage{amsmath,amssymb,amsfonts}%
\usepackage{amsthm}%
\usepackage{mathrsfs}%
\usepackage[title]{appendix}%
\usepackage{xcolor}%
\usepackage{textcomp}%
\usepackage{manyfoot}%
\usepackage{booktabs}%
\usepackage{algorithm}%
\usepackage{algorithmicx}%
\usepackage{algpseudocode}%
\usepackage{listings}%
\usepackage{todonotes}
\usepackage{colortbl}   

\usepackage{tikz}
\usetikzlibrary{positioning,arrows.meta}
\usepackage{subcaption}
\usepackage{enumitem}
\usepackage{array} 
\usepackage{makecell}
\usepackage{caption} 
\usepackage{needspace}
\usepackage{etoolbox}

\definecolor{best}{RGB}{0,114,189}
\definecolor{second}{RGB}{214,39,40}

\makeatletter
\def\cline#1{\@cline#1\@nil}
\def\@cline#1-#2\@nil{%
  \omit
  \@multicnt#1%
  \advance\@multispan\m@ne
  \ifnum\@multicnt=\@ne\@firstofone{&\omit}\fi
  \@multicnt#2%
  \advance\@multicnt-#1%
  \advance\@multispan\@ne
  \leaders\hrule\@height\arrayrulewidth\hfill
  \cr
  \noalign{\vskip-\arrayrulewidth}}
\makeatother

\theoremstyle{thmstyleone}%
\theoremstyle{thmstyletwo}%

\theoremstyle{thmstylethree}%

\begin{document}

\title[Article Title]{Augmented Graph Neural Networks for chemical classification}


\author*[1,2]{\fnm{Aditya Ganesh} \sur{Khedekar}}\email{aditya0by0@gmail.com}
\equalcont{This author made the main contribution to this work.}

\author[2]{\fnm{Simon} \sur{Flügel}}\email{simon.fluegel@uni-osnabrueck.de}

\author[1]{\fnm{Fabian} \sur{Neuhaus}}\email{fneuhaus@ovgu.de}

\author[2]{\fnm{Till} \sur{Mossakowski}}\email{till.mossakowski@uni-osnabrueck.de}

\affil*[1]{\orgdiv{Computer Science}, \orgname{Otto von Guericke University}, \orgaddress{\street{Universitätspl. 2}, \city{Magdeburg}, \postcode{39106}, \state{Saxony-Anhalt}, \country{Germany}}}

\affil[2]{\orgdiv{Computer Science}, \orgname{Osnabrück University}, \orgaddress{\street{Neuer Graben 29}, \city{Osnabrück}, \postcode{49074}, \state{Lower Saxony}, \country{Germany}}}


\abstract{Common approaches to molecule classification are encoder-based transformer models operating on textual representations of chemical structures (e.g., SMILES). These representations inherently lack crucial spatial and topological information required for effective molecule classification. Graph Neural Networks address this shortcoming by directly operating on a graph representation of molecules, but they do not explicitly utilize substructures, such as rings and functional groups, which significantly determine a molecule’s properties and cause the molecule's characteristic chemical reactions.\\

To overcome this limitation, this work proposes an augmented molecular representation, enriching the atom-based graph with \textbf{functional-group-aware nodes} that explicitly represent these chemical substructures, alongside a global node. Besides the graph representation itself, the proposed methodology includes an initialization of the graph with chemically relevant features, and a specialized pooling strategy that keeps the contributions of each layer separate. 
In the evaluation, this augmented molecule representation is applied to chemical classification tasks from the MoleculeNet benchmark and the ChEBI ontology. For a range of Graph Neural Network architectures, we show that augmenting the molecule representation significantly improves classification performance.  On ChEBI, our approach improves macro-F1 by more than 10 percentage points over the state of the art. Our approach also demonstrates competitive performance on MoleculeNet classification benchmarks, especially in the absence of any pretraining.
An ablation study shows how each part of the architecture contributes to the model's performance. 
Finally, a detailed analysis is conducted for the ChEBI ontology, identifying which ChEBI classes benefit most from the augmentation, and where improvements can still be made. 

\section*{Scientific Contribution}
This work introduces a novel molecular hierarchical representation enriched with specific chemical information for the classification of chemical structures in the ChEBI ontology. In addition, the representation includes a novel node-type-based pooling method. It outperforms existing deep learning state of the art method for ChEBI and demonstrates competitive performance on MoleculeNet classification benchmarks. 

}




\maketitle

\section{Introduction}\label{sec1}

Machine learning has achieved widespread adoption in chemistry, being utilized for diverse tasks such as the prediction of molecular properties, molecule classification, reaction prediction and drug discovery~\cite{materDeepLearningChemistry2019,wiederCompactReviewMolecular2020,liDeepLearningMethods2022}. 
Graph Neural Networks (GNNs) have seen widespread adoption for these tasks in recent years~\cite{reiserGraphNeuralNetworks2022}. They are an intuitive fit for representing molecules since they can operate directly on these graph representations, thereby successfully extracting the necessary topological information for downstream classification tasks~\cite{reiserGraphNeuralNetworks2022}. However, they have several limitations. The first is under-reaching, which limits a GNN with $k$ message-passing layers to propagating information only up to $k$ hops away.  This limitation poses a significant challenge for graph classification tasks, particularly when the prediction of a molecular property depends on the interaction between atoms or functional groups that are spatially distant within the molecule \cite{sanchez-lengeling2021a}. Addressing this by adding more layers not only increases the model size, but also leads to problems inherent to GNNs such as over-smoothing and over-squashing~\cite{alon2020bottleneck, Bishop2024}. 

A second limitation is that GNNs often fail to explicitly utilize the chemically meaningful role of implicit substructures, such as \textbf{rings} and \textbf{functional groups} (FGs). The presence of these substructures, both in isolation and in combination with others, can induce or enhance particular molecular properties~\cite{pope2018discovering}. 

To overcome these limitations, this work enriches the molecular graph by introducing \textbf{functional-group-aware artificial nodes} that explicitly represent these chemical substructures. Unlike approaches that only detect the functional groups present in a molecule, our method also explicitly labels the detected groups, enabling each artificial node to represent both the presence and the identity of a specific functional group. This is achieved using a modified version of the functional group detection algorithm introduced in~\cite{nguyen2024farm}.  Inspired by~\cite{gilmer2017neural, chen2019graph}, we also introduce a \textbf{graph node} (a.k.a. `global' or `master' node) which serves as a shortcut for information exchange between distant atoms/nodes and simultaneously aggregates and constructs a holistic representation of the entire graph. With the best-performing arrangement scheme for these artificial nodes, a rich set of chemical properties for all nodes, and a node-type-based graph pooling strategy, our neuro-symbolic method outperforms the state of the art for ChEBI ontology classification by more than \textbf{10 percentage points} and demonstrates competitive performance on MoleculeNet~\cite{wu2018moleculenet} classification datasets.

The remainder of the paper is structured as follows. Section~\ref{section:related_work} discusses related work, while Section~\ref{section:methodology} describes the methodology underlying our proposed graph augmentation approach. Section~\ref{sec:results} presents the experimental results, followed by the ablation studies in Section~\ref{sec:ablation}. 
Section~\ref{sec:discussion} provides a brief discussion of the conducted studies, and Section~\ref{sec:classwise_f1_score_analysis} provides a class-wise analysis of the augmented model for the ChEBI ontology. Finally, Section~\ref{sec:conclusion} concludes the paper, and Section~\ref{sec:futurework} discusses directions for future work.

\section{Related Work}\label{section:related_work}

In the literature, the terms ``functional groups'' (FGs) and ``motifs'' are often used interchangeably to refer to the same underlying chemical concept. We adopt this convention and use the two terms interchangeably throughout this paper.

In works such as \cite{han2023himgnn, zhang2024hierarchical}, a \textbf{separate }motif-level graph is constructed alongside the atom-level molecular graph to learn representations at different granularities. The information exchange between these two granularities is facilitated by external methods such as a Transformer~\cite{han2023himgnn} or a hypergraph attention network~\cite{zhang2024hierarchical}. The motif-level graph in \cite{zhang2024hierarchical} is constructed utilizing a simple FG detection algorithm, where nodes in this new graph correspond to the detected motifs, and edges are introduced between motifs that share at least one atom or have a direct bond between any of their constituent atoms. Feature vectors of each motif node are initialized by concatenating the accumulated features of its corresponding atoms and bonds.

These works are limited by the simple rule-based algorithms they employ to identify functional groups. For instance, the algorithm of \cite{ji2022relmole} used by \cite{han2023himgnn} relies on \textbf{only three main rules} to define substructures: rings, non-cyclic FGs, and carbon-carbon single bonds. The authors of \cite{ji2022relmole} intentionally constrained the rule for non-cyclic FGs to limit the number of trivial fragments, while the third rule ensures complete fragmentation. Consequently, this simple rule set primarily \textbf{focuses on rings} as the central type of functional group. A similarly simple algorithm is employed by \cite{zhang2024hierarchical}.

As discussed previously, information exchange between the two levels of granularity is facilitated by additional neural network modules, resulting in hybrid architectures. Consequently, the hierarchical relationships between atoms and motifs are not explicitly incorporated into a unified message-passing process. This separation also makes it more difficult to disentangle the contributions of the GNNs from those of the auxiliary neural network components. Furthermore, the prediction heads in these models include additional neural network layers beyond the GNNs. For example, \cite{zhang2024hierarchical} employs three convolution blocks, whereas \cite{han2023himgnn} incorporates a contextual self-rescaling module. As a result, the final predictions depend not only on the representations learned by the GNNs but also on the additional transformations performed by these components. 

Moreover, these approaches aggregate only two types of learned representations for prediction: one corresponding to atoms and the other to motifs. They do not explicitly incorporate a dedicated representation of the entire molecular graph, such as a global node. Finally, these approaches rely on a relatively limited set of chemical features across all nodes and do not incorporate motif-specific features for motif nodes. This may restrict the chemical information encoded in the initial node representations and limit the models' ability to capture the distinct chemical characteristics of different molecular motifs.

The closest counterpart to this work, due to its augmentation of the molecular graph with artificial nodes for identified functional groups, is HiMol~\cite{zang2023hierarchical}. Their method enhances a molecule's graph by adding artificial nodes for detected motifs and connecting these motif nodes to their corresponding atom nodes. They also integrate an additional graph node which is connected to all motif nodes. Notably, \textbf{no edges} are included between the motif nodes themselves. Regarding node feature initialization, the vectors for atom nodes are initialized using the atom’s atomic number and degree. For the artificial nodes, dummy atomic numbers are used: 119 for the graph node and 120
for the motif nodes (atomic numbers beyond the known periodic table), with the degree feature set to 0 for both. For bond feature initialization, only two features are considered: bond type and whether the bond is part of a ring. The bond type feature also distinguishes edges between atom and motif nodes, and edges between motif and graph nodes.  

The resulting augmented graph is processed by a GNN, after which three readout operations are performed to obtain representations at different granularities: (1) a pooled representation of all atom nodes, (2) a pooled representation of all motif nodes, and (3) the learned embedding of the graph-level node. These three representations are used to learn hierarchical molecular features during pretraining through different prediction objectives. Specifically, the graph-level node embedding is used to predict global molecular attributes, such as the total number of atoms and bonds, while the pooled atom-level representation is used to predict local molecular properties, including atom types, bond connections, and bond types. Notably, no explicit pretraining objective is defined for the motif-level representation.

An important distinction is that this \textbf{node-type-based pooling strategy} is used exclusively during pretraining and is discarded during fine-tuning on downstream prediction tasks. Instead, only the learned graph-level node embedding is used as input to the prediction head. Consequently, although the model learns representations at multiple granularities during pretraining, its downstream predictions rely solely on the global graph-level representation. This may limit its effectiveness on tasks that depend strongly on specific functional groups or the presence of particular atoms, where retaining and explicitly exploiting fine-grained structural information could be beneficial.

Several works, including \cite{zang2023hierarchical}, \cite{fang2023knowledge}, \cite{wu2023molformer}, and \cite{zhang2021motif}, rely on the \textbf{BRICS} algorithm \cite{degen2008art} from RDKit \cite{landrum2013rdkit} for motif detection. BRICS identifies bonds at which a molecule could be disassembled into synthetically accessible building blocks, using 16 rules derived from common chemical transformations. The resulting fragments are not necessarily functional groups: BRICS can even split through functional groups such as amides or esters, as its objective is retrosynthetic decomposition rather than the identification of chemically defined functional groups.
Another drawback of BRICS is that its fragmentation is limited to these specific retrosynthetic rules, often resulting in an excessive number of fragments (e.g., over 100,000 unique fragments in \cite{zhang2021motif}'s data). Many of these fragments are minor variations of the same core substructure (like a furan ring with various halogen substitutions), and a large portion of the vocabulary appears very infrequently (fewer than five times). To address this issue, many cited studies employ post-processing strategies to minimize structural variations, but BRICS remains fundamentally limited to common substructures rather than FG specifics, and it lacks the ability to label the fragments it detects.

To circumvent these drawbacks, we utilize a functional-group-aware, rule-based detection algorithm from \cite{nguyen2024farm}, with minor modifications that are discussed in Section~\ref{subsec:fg_algo}. This algorithm ensures accurate identification of non-ring functional groups (FGs) based on specific chemical characteristics relevant to each group and provides explicit labels for the identified groups. With its extensive set of rules, the method can \textbf{accurately} detect \textbf{101 common non-ring functional groups} (see Appendix B.1 of \cite{nguyen2024farm}), as well as all ring-containing functional groups.

In contrast, all previous methods are unable to label the detected functional groups. Consequently, they cannot initialize the properties of artificial nodes corresponding to these groups with FG-specific characteristics. Instead, they typically initialize FG nodes by aggregating the properties of their constituent atom nodes or by assigning dummy feature vectors. Moreover, they use a very limited set of chemically relevant features to initialize the features of atom nodes, FG nodes and graph nodes. In our work, we explicitly initialize each incorporated artificial FG node with properties specific to the corresponding identified motif (see Table~\ref{tab:withprops_per_node}, Section~\ref{sec:withprops}), making them \textbf{FG-aware nodes}, and the graph node is initialized with a rich set of molecule-level properties. This enables the model to learn richer and more chemically meaningful representations for the downstream task.

In addition, we introduce a molecular graph augmentation strategy that employs a different arrangement of artificial nodes compared to HiMol and other related approaches. Through our ablation studies, we demonstrate that this configuration achieves the best classification performance among the augmentation schemes evaluated. Furthermore, we employ \textbf{node-type-based graph pooling} to separately aggregate representations from different node types, exposing the model to chemical information at each granularity for prediction.

\section{Methodology}
\label{section:methodology}

In this section, we first establish the baseline models used in our study in Section~\ref{sec:baseline}. We then describe our proposed approach in Section~\ref{subsec:our_approach}, which consists of four main components, each presented in a separate subsection.

\subsection{GNN Architectures and Baselines}
\label{sec:baseline}

To conduct our study, we utilize four GNN architectures: \textbf{R-GGCN}~\cite{bresson2017residual}, \textbf{GINE}~\cite{hu2019strategies}, \textbf{GAT}~\cite{velivckovic2017graph} and \textbf{GATv2}~\cite{brody2021attentive}.
Our baseline models for these architectures use the standard molecular graph, without any augmentation, as their input. All our proposed GNN models utilized in this study adhere to the same layer-wise architecture, which is summarized in Table~\ref{tab:layerwiseGNNarchitect}. This consistency allows for direct comparison with the baselines. The initial message passing layer (Input Layer) maps the input node properties to an embedding size of 256.

\begin{table*}[h!]
\centering
\begin{tabular}{|c|c|c|c|}
    \hline
    \rowcolor{gray!20} \textbf{Convolution Layer} & \textbf{Input Channels} & \textbf{Output Channels} & \textbf{Activation} \\ \hline
    Input Layer (Layer 1) & $p$ & 256 & ELU \\ \hline
    Hidden Layer (Layer 2) & 256 & 256 & ELU \\ \hline
    Hidden Layer (Layer 3) & 256 & 256 & ELU \\ \hline
    Output Layer (Layer 4) & 256 & 512 & ELU \\ \hline
\end{tabular}
\caption{Layer-wise architecture of the GNN models.}
\label{tab:layerwiseGNNarchitect}
\end{table*}

The initial state of our node (atom) and edge (bond) embeddings for the above GNN baseline models is set using the properties listed in Table~\ref{tab:basefeatures}, which are extracted via RDKit \cite{landrum2013rdkit}. More detailed information regarding these specific properties can be found in Appendix~\ref{app:properties}.

\begin{table*}[h!]
    \centering
    \begin{tabular}{|c|l|c||c|l|c|}
        \hline
        \multicolumn{3}{|c||}{\textbf{Atom node features}} & \multicolumn{3}{c|}{\textbf{Bond features}} \\
        \hline
        No. & Feature & Count & No. & Feature & Count \\
        \hline
        1 & Atom Aromaticity     & 1   & 1 & Bond Aromaticity & 1 \\
        2 & Atom Charge          & 13  & 2 & Bond Type        & 6 \\
        3 & Atom Hybridization   & 7   & 3 & Bond In Ring     & 1 \\
        4 & Atom NumHs           & 8   &   &                  &   \\ 
        5 & Atom Type        & 119 &   &                  &   \\
        6 & Num of Atom Bonds  & 13  &   &                  &   \\
        \hline
        \textbf{Total} & \textbf{--} & \textbf{161} & \textbf{Total} & \textbf{--} & \textbf{8} \\
        \hline
    \end{tabular}
    \caption{Initialization of node (atom) and edge (bond) features for the baseline.}
    \label{tab:basefeatures}
\end{table*}

We further compare our proposed approach with HiMol~\cite{zang2023hierarchical} and Chebifier \cite{glauer2024chebifier} in Section~\ref{sec:results}. Our primary evaluation is conducted on the ChEBI ontology (specifically ChEBI50). Given the relatively challenging nature of the ChEBI classification task, characterized by the large number of classes and the complexity of the underlying chemical ontology, we conduct the majority of our experiments and ablation studies on this dataset. This enables us to evaluate the effectiveness of our proposed approach under a challenging multi-label ontology classification setting.

In addition to ChEBI, we evaluate our approach on six MoleculeNet~\cite{wu2018moleculenet} benchmark datasets and compare its performance with HiMol. The results for these benchmarks are also presented in Section~\ref{sec:results}.

\subsection{The Augmented GNN Architecture}\label{subsec:our_approach}

Our proposed approach consists of four main components:

\begin{enumerate}
    \item Robust rule-based functional group detection (Section~\ref{subsec:fg_algo}),
    \item A molecular graph augmentation strategy (Section~\ref{subsec:molecular_graph_augmentation}),
    \item A rich set of chemical features for node and edge initialization (Section~\ref{sec:withprops}), and
    \item A node-type-based graph pooling strategy (Section~\ref{sec:graph_pool}).
\end{enumerate}

The contribution of each component is evaluated independently through the ablation study presented in Section~\ref{sec:ablation}.

\subsubsection{Functional Group Detection Algorithm}\label{subsec:fg_algo}

Identifying functional groups in molecules necessitates an appropriate algorithm, whether it be rule-based, clustering-based, or otherwise. For this work, we begin by extracting the parsed molecule for every data point and then apply the modified rule-based functional group detection algorithm from \cite{nguyen2024farm}. This algorithm operates by traversing the molecular graph, analyzing each atom and its neighbors based on specific atom and bond properties. These properties act as critical indicators for the precise identification and subsequent labeling of the functional group to which each atom belongs.

For non-ring functional groups, the detection logic proceeds by examining each atom's characteristics, including its type, charge, neighbors, neighbors of neighbors,  bonded hydrogen atoms, and the types of bonds it forms with those neighbors. For example, oxygen-containing groups are identified through carbon-oxygen connectivity and the aforementioned characteristics of nearby atoms. A subset of this rule-based procedure is elaborated in Appendix~\ref{appendix:procedure_rule}. These context-specific rules allow for a more chemically meaningful, functional-group-aware fragmentation of the molecules. With its extensive set of rules, the algorithm is able to accurately detect 101 common non-ring functional groups (see Appendix B.1 of \cite{nguyen2024farm} for the list).

Rings are also treated as functional groups within this logic and are labeled according to their size (e.g., a six-atom ring is labeled as `RING\_6'). Because this initial labeling logic was designed as input for a Transformer model, an entire \textbf{fused ring system} was originally treated as a single group and labeled by ordering the sizes of its constituent rings by atom index (e.g., a fused ring composed of a 4-atom, 3-atom, and 6-atom ring was labeled `RING\_4\_3\_6'). This method creates a large, sparse vocabulary, generating approximately 2,000 unique ring tokens across ChEBI, most of which are used by only a few molecules in the dataset. To overcome this sparsity, we modify the algorithm to treat \textbf{each individual ring} within a fused ring system as a separate functional group. This change significantly reduces the number of ring-related tokens in our vocabulary to only 63 for the ChEBI train dataset. As highlighted by \cite{yu2022molecular}, using size-specific ring tokens (like `RING\_6') rather than a generic `RING' token is crucial, as the generic token would be associated with most molecules, providing no discriminative information for learning distinctive molecular representations.

Rare atoms (such as silver or iron) that do not belong to any defined functional group, or certain fragments not assigned to a specific group, are formally treated as a functional group to ensure a complete division of the molecule. In the original algorithm, this was achieved by labeling them with their chemical symbol and charge, which unnecessarily increased the functional group label vocabulary size. To address this challenge more efficiently, we modified the algorithm such that these rare atoms are still treated as separate formal functional groups, ensuring that they remain distinct nodes in the augmented molecular graph, but they all share a common, generic label category `\textbf{NO\_FG}' in the functional group vocabulary. 

With these modifications, the functional group vocabulary (i.e., the set of unique functional groups identified across the entire ChEBI train dataset) used in this work comprises a total of \textbf{160 tokens}: 63 associated with ring structures, 95 corresponding to non-ring functional groups, and two special tokens (one representing the graph node and one for the `NO\_FG' label). Please refer to Appendix~\ref{app:properties} for the list of identified groups for ChEBI and the MoleculeNet datasets.

\subsubsection{Molecular Graph Augmentation}
\label{subsec:molecular_graph_augmentation}

To expose the implicit chemical information present in molecular structures, we augment the conventional molecular graph with chemically meaningful artificial nodes. Specifically, we employ the functional group detection algorithm described in Section~\ref{subsec:fg_algo} to identify functional groups within a molecule. The original molecular graph is then augmented with artificial nodes representing these functional groups, along with an additional graph-level node that captures global molecular information.

\begin{figure*}[h!] 
    \centering
    \includegraphics[width=0.7\textwidth]{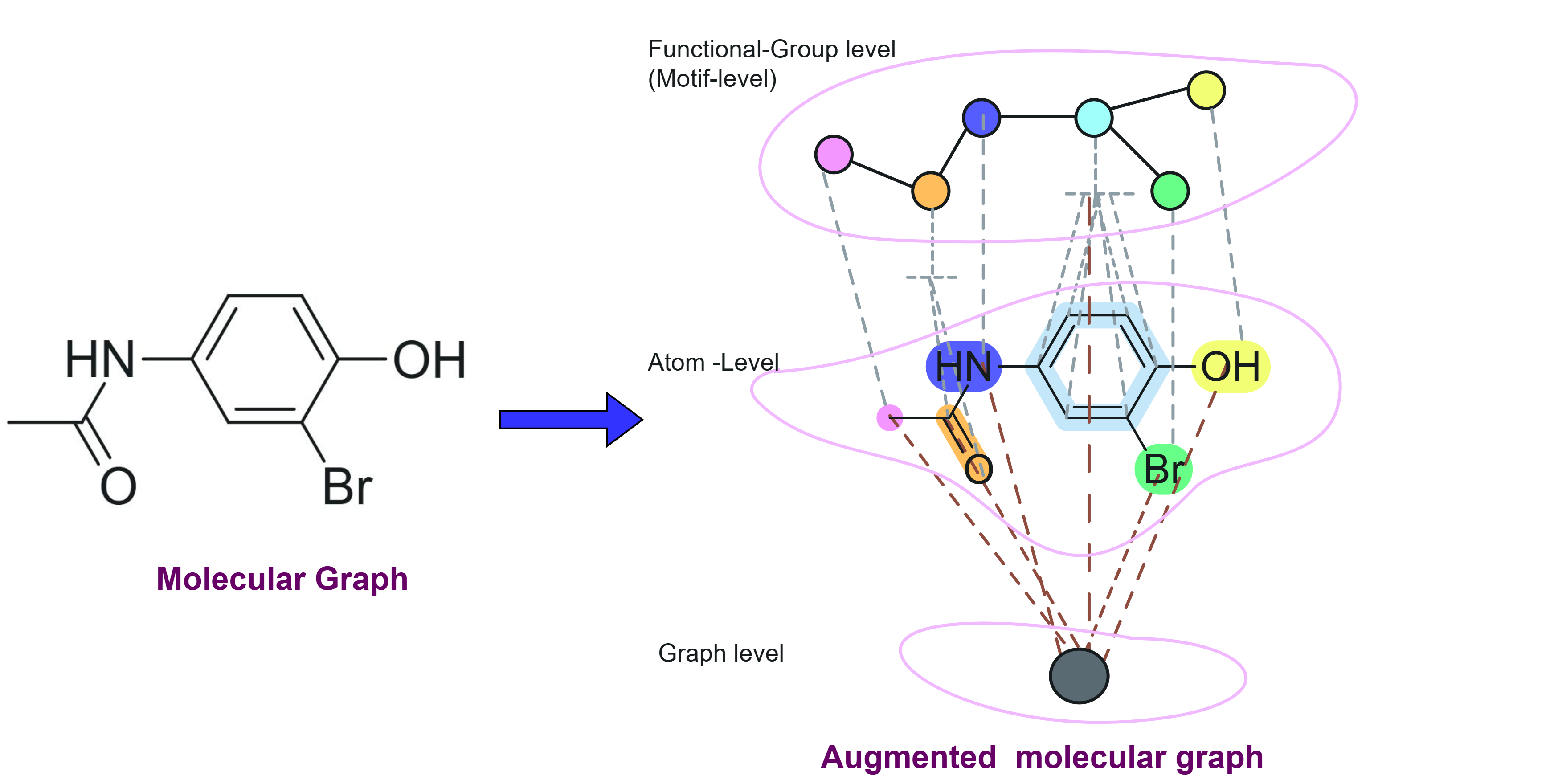} 
    \caption{Illustrative molecular graph augmentation.}
    \label{fig:mol_to_aug_mol}
\end{figure*}

A distinct artificial node is introduced for each detected functional group. Each functional group node is connected to all atom nodes belonging to the corresponding functional group (e.g., all atoms constituting a ring are connected to the ring node), as illustrated in Figure~\ref{fig:mol_to_aug_mol}. Furthermore, an edge is added between two functional group nodes whenever a chemical bond exists between any pair of atoms belonging to the respective functional groups. Finally, a graph-level node is introduced and connected to every atom node, enabling efficient aggregation of global molecular information.

Throughout this paper, we refer to this augmented graph representation as \textbf{GwA+FGwA+E} (Graph node with atoms, Functional Group nodes with atoms, with edges between Functional Group nodes). Figure~\ref{fig:mol_to_aug_mol} illustrates the complete graph augmentation process. In the ablation study (Section~\ref{subsec:ablation_graph_aug}), we demonstrate that this particular augmentation scheme of functional group nodes and graph node provides the most significant performance improvement among all examined alternative augmentation schemes and analyze the underlying reasons for its effectiveness.

\subsubsection{Chemical Properties Initialization}
\label{sec:withprops}

We also initialize the features of the introduced artificial nodes in our augmented molecular graph  with \textbf{type-specific chemical properties} as listed in  Table~\ref{tab:withprops_per_node}. 

\begin{itemize}
    \item \textbf{Atom Nodes}: Atom properties remain the same as for the baseline (see Section~\ref{sec:baseline}), with the addition of a \textbf{Node Level} feature (to differentiate it from FG nodes and the graph node).
    \\
    \item \textbf{Functional Group Nodes}: Beyond the Node Level feature, these artificial nodes are initialized with properties that characterize the specific chemical motif they represent. These properties include the explicit type of functional group, whether the FG contains alkyl groups, and its capability to act as a hydrogen bond donor or acceptor. The full details of these properties are provided in Appendix~\ref{app:properties}.
    \\
    \item \textbf{Graph Node}: In addition to the Node Level feature, the graph node is augmented with 200 global descriptors derived from the 2D molecular structure, such as counts of aromatic rings, molecular weight, etc. (see Appendix~\ref{app:properties} for more information). Alternatively, the graph node can be initialized with a vector of 200 zeros, corresponding to the dimensionality of the global descriptor vector. The choice between using molecular descriptors and zero initialization is treated as a hyperparameter, allowing the model to adapt to the usefulness of these descriptors for a given dataset. Refer to ablation study of properties (Section \ref{subsec:ablation_props}) for further information.
\end{itemize}
To ensure feature vectors across all node types share the same dimensionality, all atom and FG node tensors are padded with zeros to match the size of the longest vector (203). For the edges, the initial features are updated to include an \textbf{Edge Level} property. This property allows the model to distinguish between the four different types of connections present in the augmented graph: edges between atoms (bonds), edges between an atom and an FG node, edges between two FG nodes, and edges connecting to the graph node (see Table~\ref{tab:withprops_per_node}). 

\begin{table*}[h!]
\centering 


\centering
\small
\begin{tabular}{|l|l|c|}
\hline
\textbf{Component} & \textbf{Properties} & \textbf{Count} \\
\hline
\multirow{3}{*}{Graph Node}
& Node Level & 3 \\
& RDKit2DNormalized or Zeros & 200 \\
\cline{2-3}
& \textbf{Total} & \textbf{203} \\
\hline
\multirow{6}{*}{FG Node}
& Node Level & 3 \\
& FG Type & 160 \\
& IsFGAlkyl & 1 \\
& IsHydrogenBondAcceptorFG & 1 \\
& IsHydrogenBondDonorFG & 1 \\
\cline{2-3}
& \textbf{Total} & \textbf{166} \\
\hline
\multirow{8}{*}{Atom Node}
& Node Level           & 3 \\
& Atom Aromaticity     & 1   \\
& Atom Charge          & 13  \\
& Atom Hybridization   & 7   \\
& Atom NumHs           & 8   \\
& Atom Type             & 119 \\
& Number of Atom bonds  & 13  \\
\cline{2-3}
& \textbf{Total} & \textbf{164} \\
\hline
\multirow{5}{*}{Edge Properties}
& Edge Level & 4 \\
& Bond Type & 6 \\
& Bond in Ring & 1 \\
& Bond Aromaticity & 1 \\
\cline{2-3}
& \textbf{Total} & \textbf{12} \\
\hline
\end{tabular}
\vspace{0.5em} 
\captionof{table}{Initial properties for different node types and edges for an augmented graph. Counts are based on the ChEBI dataset.}
\label{tab:withprops_per_node}

\end{table*}

\subsubsection{Node-Type-Based Graph Pooling}\label{sec:hierarchical_graph_pool}
\label{sec:graph_pool}

In graph classification, the node embeddings of the last layer are commonly aggregated into a single vector, typically via summation, which is then fed into the classifier. In our augmented graph, however, this single vector would merge three different types of nodes: atom nodes, FG nodes, and the graph node. Since a molecule typically contains substantially more atoms than functional groups, and there is only one graph node, the sum is dominated by the atom nodes, and the rich features learned by the FG nodes and the graph node are \textbf{diluted}.

As discussed in Section~\ref{section:related_work}, \cite{zang2023hierarchical} employs node-type-based pooling during multi-level pretraining, using atom-node representations to predict atom-level properties and the graph-node representation to predict molecular-level properties. However, this pooling strategy is not retained for downstream prediction tasks. Inspired by this and the need to prevent the potential dilution of hierarchical features, rather than aggregating all information into a single representation, we adopt a similar separate pooling strategy where learned representations are first separated by node type before being fed to the classification layer:

\textbf{Atom-Motif-Graph Node Pooling (AMGPool)}: This approach employs a finer granularity of separation, distinguishing representations into three sets: \textbf{atom nodes}, \textbf{Functional Group (FG) nodes}, and the single \textbf{graph node}. Aggregation is performed separately on the atom node set and the FG node set, yielding two vectors. These two vectors are then concatenated with the single vector corresponding to the graph node and passed to the classifier, which consists of a single linear layer that merely maps to the number of classes without any non-linearity.


\begin{figure}[h!] 
    \centering
    \includegraphics[width=0.7\textwidth]{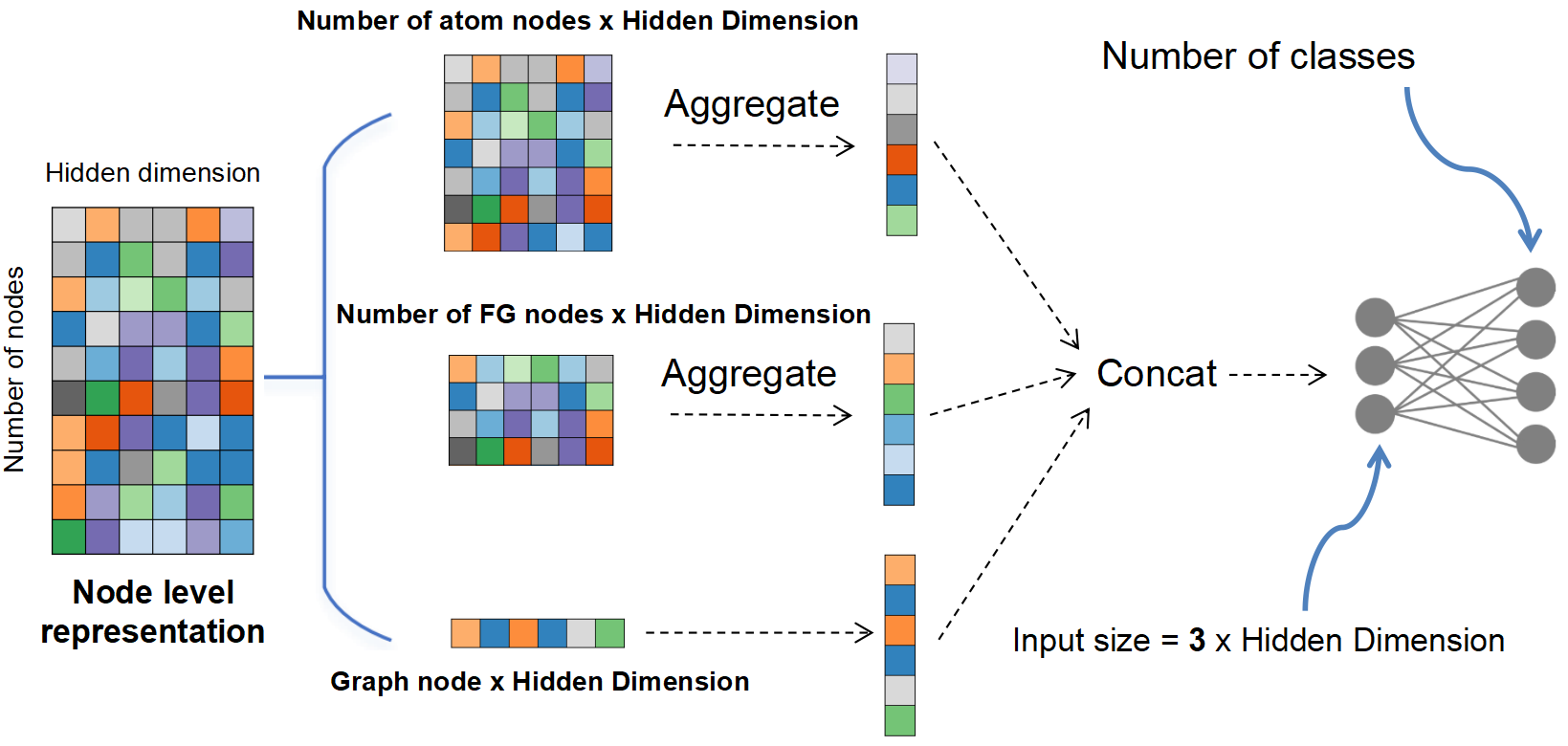} 
    \caption{Atom-Motif-Graph Node Pooling (\textbf{AMGPool}).}
    \label{fig:AMGPool}
\end{figure}

This enhancement is also motivated by the idea that the model can internally select which \textbf{level of granularity} is most crucial for the downstream classification task, or which specific features from each hierarchical component (atom, motif, and graph node) are most important. This selection mechanism is implicitly executed by the \textbf{linear classification layer}, which learns to assign lower weights to less informative features originating from a specific component, thus performing a soft, data-driven feature selection.

As shown in the ablation study in Section~\ref{subsec:ablation_pooling}, separating the learned representations by node type yields the smallest performance improvement on the ChEBI task among the components investigated.

\section{Results}\label{sec:results}
In this section, we present and compare the performance of our proposed approach with existing methods across multiple molecular classification tasks. Section~\ref{subsec:chebi_eval} presents the evaluation on the ChEBI ontology, a chemical ontology multi-label classification task involving approximately 192K molecules and 1,509 classification labels. ChEBI serves as the primary evaluation benchmark in this study, and the majority of our experiments focus on this dataset. In addition, Section~\ref{subsec:moleculenet_eval} evaluates our approach on classification datasets from MoleculeNet, which vary in scale, comprising approximately 1,400 to 8,600 samples and ranging from binary tasks to 617 classes in the ToxCast dataset.

\subsection{ChEBI Evaluation}\label{subsec:chebi_eval}

To evaluate our proposed approach on the ChEBI ontology classification task, we use the ChEBI50 dataset, which includes classes from ChEBI release 252 that have at least 50 SMILES-annotated members. Glauer et al.~\cite{glauer2024chebifier} adopted ChEBI50 following a user study in which participants expressed a preference for predictions involving more specific chemical classes. The ChEBI50 dataset addresses this preference by retaining a broad range of classes, including more specific categories, while filtering out classes with insufficient representation. The remaining data hyperparameter settings are described in Section~\ref{subsec:datahyperparams}. Following filtering and preprocessing, the resulting dataset contains 192,467 molecules and 1,509 classification labels (tasks).

We evaluate our approach using the four GNN architectures described in Section~\ref{sec:baseline}. Since GATv2 has more trainable parameters than GAT in its standard configuration, Brody et al.~\cite{brody2021attentive} proposed a constrained variant to enable a more controlled comparison. We also include this variant, referred to as \textbf{GATv2-Constrained} throughout this paper, to help isolate the effect of architectural differences from differences in model capacity.

Glauer et al.~\cite{glauer2024chebifier} evaluate ChEBI classification using micro-F1 and macro-F1 scores, reflecting overall and class-wise performance, respectively. As participants in the user study expressed more interest in predictions for specific classes at lower levels of the ontology than in broader classes at higher levels, we \textbf{prioritize macro-F1} as the primary evaluation metric, while reporting micro-F1 as a secondary metric for the ChEBI50 dataset.

As discussed in Section~\ref{sec:withprops}, the choice between initializing the graph node with RDKit-derived global molecular descriptors or a zero vector, in addition to the \textit{Node Level} feature, is treated as a hyperparameter for our augmented model, that depends on the usefulness of these descriptors for the underlying classification task. For all experiments on ChEBI, we initialize the graph node with the \textit{Node Level} feature and a vector of 200 zeros. This choice is based on the findings of the ablation study presented in Section~\ref{subsec:ablation_props}


\begin{table*}[h]
\centering
\caption{Validation performance comparison between baselines and the proposed Augmented-AMGPool models across different architectures on the ChEBI dataset.}
\label{tab:model_comparison}
\begin{tabular}{lcccc}
\toprule
\textbf{Model} & \textbf{Macro-F1} & \textbf{Micro-F1}  & \textbf{GNN Params} & \textbf{Classifier Params} \\
\midrule
\multicolumn{5}{c}{\textit{Baselines}} \\
\midrule
GINE & $0.6428 {\scriptstyle \pm 0.0039}$ & $0.8848 {\scriptstyle \pm 0.0007}$ & 773K & 774K \\
RGGCN & $0.6645 {\scriptstyle \pm 0.0025}$ & $0.8876 {\scriptstyle \pm 0.0009}$ & 1.2M & 774K \\
GAT & $0.6558 {\scriptstyle \pm 0.0005}$ & $0.8772 {\scriptstyle \pm 0.0007}$ & 1.3M & 774K \\
GATv2-Constrained & $0.6584 {\scriptstyle \pm 0.0010}$ & $0.8809 {\scriptstyle \pm 0.0003}$ & 1.3M & 774K \\
GATv2 & $0.6661 {\scriptstyle \pm 0.0048}$ & $0.8876 {\scriptstyle \pm 0.0015}$ & 2.5M & 774K \\

\midrule
\multicolumn{5}{c}{\textit{Our proposed approach}} \\
\midrule
GINE & $0.7282 {\scriptstyle \pm 0.0048}$ & $0.9151 {\scriptstyle \pm 0.0005}$ & 788K & 2.3M \\
RGGCN & $0.7237 {\scriptstyle \pm 0.0041}$ & $0.9035 {\scriptstyle \pm 0.0022}$ & 1.3M & 2.3M \\
GAT & $0.7232 {\scriptstyle \pm 0.0027}$ & $0.9036 {\scriptstyle \pm 0.0015}$ & 1.3M & 2.3M \\
GATv2-Constrained & $0.7340 {\scriptstyle \pm 0.0041}$ & $0.9099 {\scriptstyle \pm 0.0015}$ & 1.3M & 2.3M \\
\textbf{GATv2} & $\textbf{0.7421} {\scriptstyle \pm 0.0018}$ & $\textbf{0.9144} {\scriptstyle \pm 0.0005}$ & 2.5M & 2.3M \\
\bottomrule
\end{tabular}
\end{table*}


As shown in Table~\ref{tab:model_comparison}, our augmented model consistently outperforms its corresponding baseline across all evaluated GNN architectures in terms of validation performance, without introducing significant additional trainable parameters into the core GNN. 
Although node-type-based graph pooling increases the number of parameters in the classification head, the ablation study conducted in Section~\ref{subsec:ablation_pooling} shows that its contribution to performance improvement is relatively small. These findings suggest that the majority of the observed performance gains stem from our molecular graph augmentation strategy and the initialization of each node type with its corresponding chemically meaningful properties. 

Among the architectures examined, GATv2 achieves the best validation performance when combined with our augmentation approach. We therefore select GATv2 as the backbone for our augmented model and evaluate its test performance against HiMol. To ensure a fair comparison, we fine-tune HiMol on the same version (v252) of the ChEBI50 dataset used throughout our experiments. We further optimize its hyper-parameters, including the learning rate of the GNN, learning rate of the classifier head and dropout rate, to achieve the best possible performance on ChEBI50. In addition, we also compare our graph-based approach with the encoder-based transformer model employed in Chebifier~\cite{glauer2024chebifier}, specifically the ELECTRA model. We train ELECTRA on the same version of the ChEBI ontology and evaluate it on the identical holdout test set, thereby ensuring a consistent and fair comparison.

\begin{table*}[h]
\centering

\caption{Test performance comparison between our approach and other methods on the ChEBI dataset.}
\label{tab:model_comparison_test}
\begin{tabular}{lcccc}
\toprule
\textbf{Model} & \textbf{Macro-F1} & \textbf{Micro-F1}  & \textbf{Model Params} & \textbf{Classifier Params} \\
\midrule

ELECTRA~\cite{glauer2024chebifier}
& $0.6401 {\scriptstyle \pm 0.0051}$
& $0.8834 {\scriptstyle \pm 0.0023}$
& 5.1M & 453K \\

HiMol~\cite{zang2023hierarchical}
& $0.3838	 {\scriptstyle \pm 0.0018}$
& $0.8079	 {\scriptstyle \pm 0.0004}$ 
& 5.3M & 518K \\

Our approach
& $\textbf{0.7466} {\scriptstyle \pm 0.0022}$
& $\textbf{0.9157} {\scriptstyle \pm 0.0009}$
& 2.5M & 2.3M \\

\bottomrule
\end{tabular}
\end{table*}

The test results presented in Table~\ref{tab:model_comparison_test} demonstrate that our approach significantly outperforms both HiMol and Chebifier while maintaining a comparable overall model size. Notably, the number of parameters in our core GNN is approximately half that of the corresponding core model components in the competing approaches. In contrast, our classification head contains more than four times as many parameters as those of the other two approaches.

As discussed in Section~\ref{sec:graph_pool}, our approach employs a single linear layer without a nonlinear activation function to map the node-type-based pooled representation to the output class space. Therefore, the increased parameter count in the classification head does not necessarily account for the observed performance gains. This observation is further supported by the ablation study presented in Section~\ref{subsec:ablation_pooling}: with standard pooling, our approach has only approximately 774K parameters in the classification head while exhibiting performance similar to that of node-type-based pooling on the validation set. Furthermore, evaluating our approach with standard pooling on the test set yields a macro-F1 score of $0.7374 {\scriptstyle \pm  0.0016}$ and micro-F1 score of $0.9136 {\scriptstyle \pm 0.0013} $, with our approach continuing to outperform both HiMol and Chebifier.

ELECTRA, an encoder-based transformer architecture employed by Chebifier~\cite{glauer2024chebifier}, processes SMILES strings, a linear, text-based representation of chemical structures, for prediction. Although SMILES strings offer a simple representation of molecular structure, they inherently lack crucial spatial and topological information required for effective molecular prediction tasks. Additionally, they fail to explicitly capture the implicit substructures, such as rings and functional groups. These limitations may make it more challenging for Transformer-based models operating directly on SMILES to capture chemically relevant structural patterns, potentially affecting their performance compared with graph neural networks, which operate on an explicit representation of molecular connectivity. 

The classification of many ChEBI ontology classes is strongly associated with the presence of specific atoms and functional groups within a molecule. Consequently, both atom-level and motif-level information are important for effectively capturing the chemical characteristics relevant to the ChEBI ontology. As discussed in Section~\ref{section:related_work}, HiMol has several limitations in this regard. In particular, although it learns representations at the atom, motif, and global levels, its prediction is performed solely based on the learned graph-level representation of the transformed molecular graph, discarding the learned atom-level and motif-level representations. This may have limited the model's ability to exploit fine-grained chemical information for ChEBI classification and could also partly explain why HiMol, despite employing a GNN, does not necessarily outperform transformer-based approaches. 

Furthermore, even if the atom-level and motif-level representations were explicitly incorporated into the prediction process, HiMol would remain subject to other considerable limitations. These include the use of \textbf{only two chemical features} for node initialization, a \textbf{relatively simple rule-based algorithm} for functional group identification, and the \textbf{absence of functional-group-aware chemical properties} for initializing motif nodes. Together, these limitations may restrict the model's ability to capture and exploit the detailed chemical information required for fine-grained ChEBI ontology classification.

\subsection{MoleculeNet Evaluation}
\label{subsec:moleculenet_eval}

To evaluate the generalizability of our approach beyond ChEBI and compare its performance with HiMol, we conduct experiments on the same six MoleculeNet~\cite{wu2018moleculenet} classification tasks considered by HiMol.  Although HiMol uses scaffold splits for all six datasets, the MoleculeNet paper~\cite{wu2018moleculenet} and the DeepChem\footnote{\url{https://deepchem.readthedocs.io/en/latest/api_reference/moleculenet.html}} community recommend scaffold splits for BACE and BBBP, and random splits for Tox21, ToxCast, SIDER, and ClinTox. To ensure a fair comparison under consistent data-splitting protocols, we therefore evaluate HiMol using the corresponding DeepChem data splits.

As discussed in Section~\ref{sec:withprops}, as a hyperparameter choice, we initialize the graph node of our augmented model for MoleculeNet datasets with the RDKit derived global molecular descriptors, in addition to \textit{Node Level} property. Our experimental results suggest that incorporating these descriptors yields better benefits than zero-initialization setting.

We report the mean test ROC-AUC over several independent runs for both methods, following the standard evaluation practice for MoleculeNet classification tasks. For completeness, we also report the corresponding F1 scores of both methods in Table~\ref{tab:f1_moleculenet} of Appendix~\ref{f1_moleculenet}. To ensure a consistent comparison, we align the experimental settings, including batch size, learning rate for the GNN, learning rate for the classifier head, dropout rate, and number of training epochs, with those reported in Supplementary Table~4 of the HiMol paper~\cite{zang2023hierarchical}, along with batch normalization which is set as a default in their GNN architecture.

HiMol pretrains its model on approximately 250,000 molecules from the ZINC15 dataset using the multi-level supervised training strategy proposed in its paper, before fine-tuning it on individual MoleculeNet classification tasks. To provide a comprehensive and fair comparison, we report two sets of results:

\begin{enumerate}
\item \textbf{Pretrained models}: We compare our approach with HiMol when both models are pretrained using the same ZINC15 dataset and pretraining strategy used in the HiMol paper, followed by fine-tuning on each MoleculeNet classification task.

\begin{table*}[h!]
\centering
\begin{tabular}{|l|c|c|c|c|c|c|}
    \hline
    \rowcolor{gray!20}
    \textbf{Method} & \textbf{BACE} & \textbf{BBBP} & \textbf{Tox21} & \textbf{ToxCast} & \textbf{SIDER} & \textbf{ClinTox} \\ \hline

    \textbf{HiMol}
    & $\mathbf{0.8320} {\scriptstyle \pm 0.0070}$
    & $0.7026 {\scriptstyle \pm 0.0092}$
    & $\mathbf{0.8598} {\scriptstyle \pm 0.0048}$
    & $\mathbf{0.7502} {\scriptstyle \pm 0.0022}$
    & $\mathbf{0.6509} {\scriptstyle \pm 0.0083}$
    & $0.7072 {\scriptstyle \pm 0.0342}$
    \\ \hline

    \textbf{Ours}
    & $0.7894 {\scriptstyle \pm 0.0119}$
    & $\mathbf{0.7292} {\scriptstyle \pm 0.0104}$
    & $0.8312 {\scriptstyle \pm 0.0026}$
    & $0.7355 {\scriptstyle \pm 0.0039}$
    & $0.6484 {\scriptstyle \pm 0.0066}$
    & $\mathbf{0.9046} {\scriptstyle \pm 0.0077}$
    \\ \hline

\end{tabular}
\caption{Test ROC-AUC performance on the MoleculeNet benchmark datasets with pretraining.}
\label{tab:molnet_test_with_msp}
\end{table*}

\item \textbf{Models without external pretraining}: We compare both approaches when trained directly on each MoleculeNet dataset, without additional pretraining.

\begin{table*}[h!]
\centering
\begin{tabular}{|l|c|c|c|c|c|c|}
    \hline
    \rowcolor{gray!20}
    \textbf{Method} & \textbf{BACE} & \textbf{BBBP} & \textbf{Tox21} & \textbf{ToxCast} & \textbf{SIDER} & \textbf{ClinTox} \\ \hline

    \textbf{HiMol}
    & $\mathbf{0.8103} {\scriptstyle \pm 0.0199}$
    & $0.6816 {\scriptstyle \pm 0.0073}$
    & $\mathbf{0.8492} {\scriptstyle \pm 0.0033}$
    & $0.7169 {\scriptstyle \pm 0.0064}$
    & $0.6203 {\scriptstyle \pm 0.0144}$
    & $0.6781 {\scriptstyle \pm 0.0389}$
    \\ \hline

    \textbf{Ours}
    & $0.7804 {\scriptstyle \pm 0.0175}$
    & $\mathbf{0.7286} {\scriptstyle \pm 0.0069}$
    & $0.8260 {\scriptstyle \pm 0.0058}$
    & $\mathbf{0.7383} {\scriptstyle \pm 0.0033}$
    & $\mathbf{0.6600} {\scriptstyle \pm 0.0109}$
    & $\mathbf{0.8531} {\scriptstyle \pm 0.0112}$
    \\ \hline

\end{tabular}
\caption{Test ROC-AUC performance on the MoleculeNet benchmark datasets without any pretraining.}
\label{tab:molnet_test_without_msp}
\end{table*}

\end{enumerate}

\begin{table*}[h]
\centering
\small
\setlength{\tabcolsep}{14pt}
\begin{tabular}{l|rrr|rrr}
\hline
\multirow{2}{*}{\textbf{Dataset}} &
\multicolumn{3}{c|}{\textbf{HiMol}} &
\multicolumn{3}{c}{\textbf{Ours}} \\
\cline{2-7}
& \textbf{GNN} & \textbf{Classifier} & \textbf{Total}
& \textbf{GNN} & \textbf{Classifier} & \textbf{Total} \\
\hline
BACE    & 5.3M & 131K & 5.431M & 2.5M & 1.5K   & 2.502M \\
BBBP    & 5.3M & 131K & 5.431M & 2.5M & 1.5K   & 2.502M \\
Tox21   & 5.3M & 134K & 5.434M & 2.5M & 18.4K  & 2.518M \\
ToxCast & 5.3M & 289K & 5.589M & 2.5M & 948K   & 3.448M \\
SIDER   & 5.3M & 138K & 5.438M & 2.5M & 41.5K  & 2.542M \\
ClinTox & 5.3M & 131K & 5.431M & 2.5M & 3.1K   & 2.503M \\
\hline
\end{tabular}
\caption{Number of trainable parameters in the GNN encoders, classification heads, and complete models of HiMol and our approach across MoleculeNet datasets.}
\label{tab:molnet_model_complexity}
\end{table*}

The two approaches differ considerably in their total number of trainable parameters on the MoleculeNet datasets. Table~\ref{tab:molnet_model_complexity} summarizes the model complexity of both approaches across the six MoleculeNet datasets. HiMol employs five GNN convolutional layers with approximately 5.3M trainable GNN parameters, whereas our approach uses four convolutional layers with approximately 2.5M parameters. The classification heads also differ substantially in complexity. Consequently, the total number of trainable parameters varies across datasets, with our approach requiring \textbf{nearly 50\% fewer parameters than HiMol}.

As described in Section~\ref{sec:hierarchical_graph_pool}, our approach uses a single linear layer without a nonlinear activation function to solely map the pooled graph representation to the output class space. This design keeps the classification head simple and allows us to assess and attribute the entire performance to the core GNN model. In contrast, HiMol passes the learned node embeddings through a two-layer classification head, with a nonlinear activation in the first layer. Consequently, its predictions depend on both the GNN representations and the additional nonlinear transformations performed by the classifier. These differences should be considered when interpreting the performance comparison between the two approaches. 

A further consideration is that, as noted earlier, we adopt the hyperparameters reported in the HiMol paper, which vary for each MoleculeNet dataset (Supplementary Table~4 of the HiMol paper~\cite{zang2023hierarchical}) and were specifically selected \textbf{for its best performance}. Although this choice supports a consistent comparison, these hyperparameters may not be optimal for our approach. Therefore, the results should be interpreted with this potential limitation in mind.

As shown by the ROC-AUC results in Table~\ref{tab:molnet_test_with_msp}, our approach has higher point estimates than HiMol on BBBP and ClinTox when both methods use the \textbf{pretraining strategy specifically designed for HiMol}. The performance gains observed on BBBP and ClinTox are statistically significant; the difference on SIDER is not. These findings are consistent when considering F1 and Macro-F1 scores, as reported in Table~\ref{tab:f1_moleculenet} in Appendix~\ref{f1_moleculenet}.

Without pretraining, the ROC-AUC results in Table~\ref{tab:molnet_test_without_msp} show that our approach has higher point estimates than HiMol on BBBP, ToxCast, SIDER, and ClinTox. Moreover, the improvements on all four datasets are statistically significant. The results based on F1 and Macro-F1 scores (see Table~\ref{tab:f1_moleculenet}) further favor our approach, which \textbf{outperforms HiMol on all six classification tasks}, with notable performance gains.

Despite using fewer GNN parameters and a simpler classification head, our approach achieves competitive predictive performance across the evaluated MoleculeNet benchmarks, outperforming HiMol on several tasks, particularly in the absence of external pretraining.  This suggests that our method may offer a favorable balance between predictive performance and model complexity. However, a direct comparison of parameter efficiency requires controlling for differences in classifier capacity and model size; we therefore report such a controlled comparison below.

Furthermore, the different classification head architectures may partly contribute to the observed differences in the effectiveness of pretraining. In particular, HiMol's  more complex classification head allows additional flexibility for learning task-specific transformations during fine-tuning, potentially complementing the molecular representations learned during pretraining, in contrast to our simple classification layer. This difference offers a possible explanation for the stronger pretraining benefits observed with HiMol on certain datasets, although further experiments would be needed to verify this hypothesis.

To further investigate the effect of model architecture on the observed performance differences, we adopt an architecture closely aligned with HiMol and train it without any pretraining. Specifically, we use the same underlying GNN architecture (GINE), the same number of convolutional layers, and the same layer-wise configuration, resulting in a comparable GNN model size of approximately 5.0 million trainable parameters. Furthermore, we incorporate the same classification head and use only the learned graph-level node embedding as input to the classifier, as in HiMol, thereby exactly matching the number of classifier parameters reported for HiMol in Table~\ref{tab:molnet_model_complexity}. This configuration is used only for the present comparison; the parameter counts listed for our approach in Table~\ref{tab:molnet_model_complexity} refer to the default configuration used elsewhere in this paper. By controlling for these architectural differences, we aim to isolate the contributions of the three key components of our approach: (1) a robust functional group detection algorithm, (2) an optimized augmentation strategy, and (3) a rich set of features for initializing both nodes and edges. This controlled comparison provides a more direct assessment of the effectiveness of these components in improving predictive performance. The corresponding results are reported in Table~\ref{tab:molnet_with_same_model_size}, and the corresponding F1 scores in Table~\ref{tab:f1_moleculenet_without_msp_with_same_model_size} of Appendix~\ref{f1_moleculenet}.

\begin{table*}[h!]
\centering
\begin{tabular}{|l|c|c|c|c|c|c|}
    \hline
    \rowcolor{gray!20}
    \textbf{Method} & \textbf{BACE} & \textbf{BBBP} & \textbf{Tox21} & \textbf{ToxCast} & \textbf{SIDER} & \textbf{ClinTox} \\ \hline

    \textbf{HiMol}
    & $\mathbf{0.8103} {\scriptstyle \pm 0.0199}$
    & $0.6816 {\scriptstyle \pm 0.0073}$
    & $0.8492 {\scriptstyle \pm 0.0033}$
    & $0.7169 {\scriptstyle \pm 0.0064}$
    & $0.6203 {\scriptstyle \pm 0.0144}$
    & $0.6781 {\scriptstyle \pm 0.0389}$
    \\ \hline

    \textbf{Ours}
    & $0.7283 {\scriptstyle \pm 0.0149}$
    & $\mathbf{0.7287} {\scriptstyle \pm 0.0166}$
    & $0.8402 {\scriptstyle \pm 0.0106}$
    & $\mathbf{0.7490} {\scriptstyle \pm 0.0055}$
    & $\mathbf{0.6631} {\scriptstyle \pm 0.0080}$
    & $\mathbf{0.8470} {\scriptstyle \pm 0.0233}$
    \\ \hline

\end{tabular}
\caption{Test ROC-AUC performance on the MoleculeNet benchmark datasets without any pretraining, with comparable model size and same classification head.}
\label{tab:molnet_with_same_model_size}
\end{table*}

As shown in Table~\ref{tab:molnet_with_same_model_size}, with comparable model size, the same classification head, and similar architectures and hyperparameters, our approach achieves a statistically significant improvement in mean ROC-AUC on four of the six MoleculeNet classification benchmarks.  The exceptions are BACE, where our approach exhibits a performance reduction, and Tox21, where the performance is statistically comparable. Notably, the difference on BACE is statistically significant in favor of HiMol. The corresponding F1 and Macro-F1 scores in Table~\ref{tab:f1_moleculenet_without_msp_with_same_model_size} favor our approach on five of six datasets, with significant gains.


\section{Ablation Studies}
\label{sec:ablation}

To assess the contribution of each component of our proposed approach (Section~\ref{subsec:our_approach}), we conduct a series of ablation studies. We first investigate the impact of node-type-based graph pooling in Section~\ref{subsec:ablation_pooling}. Next, in Section~\ref{subsec:ablation_props}, we examine the contribution of initializing artificial nodes with chemically meaningful, type-specific properties. Finally, we evaluate different molecular graph augmentation schemes to identify the most effective configuration in terms of classification performance in Section~\ref{subsec:ablation_graph_aug}.

\subsection{Node-Type-Based Graph Pooling}
\label{subsec:ablation_pooling}

As described in Section~\ref{sec:hierarchical_graph_pool}, our augmented model employs node-type-based graph pooling, where the learned embeddings are separated according to node type and independently aggregated. This process produces three distinct representation vectors corresponding to atom nodes, functional group nodes, and the graph-level node. In this section, we perform an ablation study to evaluate the effectiveness of this pooling strategy by comparing it with the following two alternative approaches.

\begin{enumerate}
    \item \textbf{Atom-Artificial Node Pooling (AAPool):} In this approach, the learned node representations are divided into two groups: embeddings from \textbf{atom nodes} and embeddings from all \textbf{artificial nodes} (i.e., functional group nodes and the graph-level node). The representations within each group are independently aggregated using summation, resulting in two distinct representation vectors. These vectors are then concatenated and passed to the classifier, as illustrated in Figure~\ref{fig:AAPool}.

    \begin{figure}[h!]
        \centering
        \includegraphics[width=0.7\textwidth]{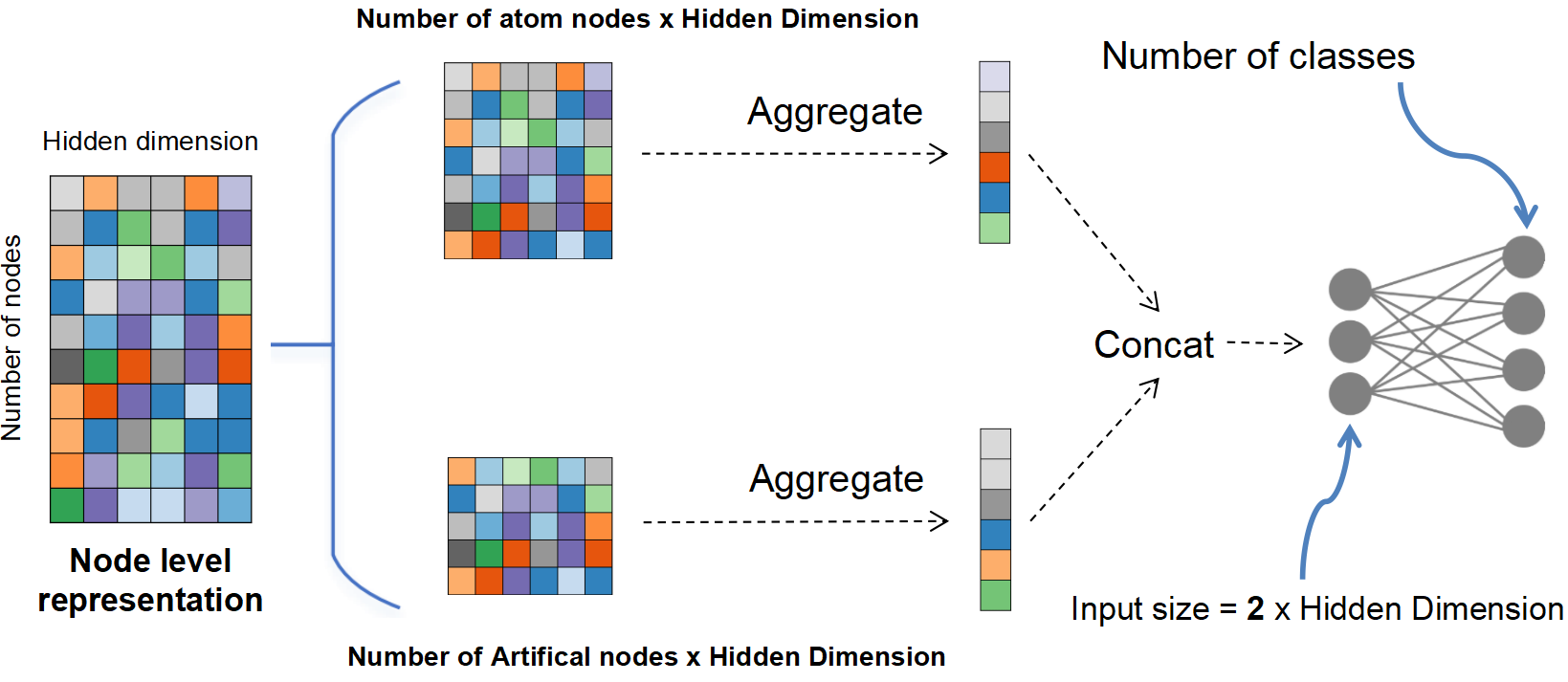}
        \caption{Atom-Artificial Node Pooling (\textbf{AAPool}).}
        \label{fig:AAPool}
    \end{figure}

    \item \textbf{Standard Graph Pooling:} In this approach, all transformed node embeddings from the final GNN layer are aggregated into a single graph-level representation vector. This vector is subsequently passed to the classification layer for prediction.
    
\end{enumerate}

\begin{table*}[h!]
\centering
\begin{tabular}{|l|c|c|c|}
    \hline
    \rowcolor{gray!20}
    \textbf{Metric} & \textbf{AMGPool} & \textbf{AAPool} & \textbf{Standard Pooling} \\ \hline

    Micro-F1 & $\textbf{0.9144} {\scriptstyle \pm 0.0005}$ & $0.9141 {\scriptstyle \pm 0.0004 }$ & $0.9130  {\scriptstyle \pm 0.0010}$ \\ \hline

    \rowcolor{green!30}
    \textbf{Macro-F1} & $\textbf{0.7421} {\scriptstyle \pm 0.0018}$ & $0.7410  {\scriptstyle \pm 0.0040}$ & $0.7310  {\scriptstyle \pm 0.0027}$ \\ \hline

    GNN params & 2.5 M & 2.5 M & 2.5 M \\ \hline

    Classifier Params & \textbf{2.3 M} & 1.5 M & 774 K \\ \hline
\end{tabular}
\caption{Classification performance comparison of AMGPool, AAPool, and Standard Pooling on the validation set of the ChEBI dataset.}
\label{tab:pool_comparison_split}
\end{table*}

As shown in Table~\ref{tab:pool_comparison_split}, `AMGPool' achieves the best validation Macro-F1, achieving higher percentage points than both `AAPool' and standard graph pooling. Although the improvement over standard pooling is modest, it demonstrates the benefit of employing separate pooling strategies for different node types, allowing the model to preserve and aggregate complementary information from each granularity. `AAPool' also improves upon standard pooling, further supporting the effectiveness of this approach. These results highlight `AMGPool' as a meaningful improvement in classification performance, particularly in Macro-F1, which provides a more balanced assessment across classes. This improvement comes with an increase in the number of classifier parameters, while the number of GNN parameters remains unchanged. Since the additional parameters are confined to the single linear layer of the classifier, which merely maps the pooled graph representation to the output class space without any nonlinear transformations, the resulting increase in model complexity is relatively limited. Overall, `AMGPool' provides a favorable trade-off between classification performance and model complexity.

\subsection{Chemical Properties Initialization}
\label{subsec:ablation_props}

Our augmented model is trained by initializing each node and edge representation with chemically relevant properties, as detailed in Table~\ref{tab:withprops_per_node}, Section~\ref{sec:withprops}. To investigate the contribution of these node-type-specific chemical properties to classification performance, we conduct an ablation study in which chemical properties are selectively assigned to specific node types, while the remaining node types are initialized with zero-valued features.

For this analysis, we retain the original \textit{Node Level} property for all nodes in the augmented graph. For example, when evaluating the impact of initializing chemical properties for atom nodes only, we use all properties listed for atom nodes in Table~\ref{tab:withprops_per_node}. For functional group nodes and the graph-level node, we retain only the \textit{Node Level} property and initialize the remaining feature dimensions with zeros to maintain the same feature dimensionality (203 dimensions). This design allows us to isolate the contribution of node-type-specific chemical information and attribute performance changes to the presence or absence of particular chemical properties, rather than to the model's inability to distinguish between atom nodes, functional group nodes, and the graph-level node due to the lack of node-type information. Furthermore, we employ standard graph pooling in all experiments to exclusively evaluate the performance gains introduced by chemical property initialization, independent of the effects introduced by node-type-based graph pooling.

First we perform an ablation study to determine the contribution of global molecular descriptors to the classification task on ChEBI, where classes are strongly associated with atom-level and functional-group-level information.  We conduct two experiments that differ only in the initialization of the graph node. In the first experiment, the graph node is initialized with \textit{Node Level} feature and the 200 global molecular descriptors extracted from the 2D molecular structure using RDKit (see Section~\ref{sec:withprops}). In the second experiment, the graph node is instead initialized with the \textit{Node Level} feature and a vector of 200 zeros, matching the dimensionality of the global descriptor vector. Note that all the other node properties and initialization settings remain unchanged, as described in Table~\ref{tab:withprops_per_node}. The results of this ablation study is shown in Table~\ref{tab:chebi_global_descriptors}.

\begin{table*}[h]
\centering

\begin{tabular}{lcc}
\toprule
\textbf{Graph Node Initialization} & \textbf{Macro-F1} & \textbf{Micro-F1} \\
\midrule
Node Level + RDKit Descriptors
& $0.7174 \pm 0.0017$
& $0.9042 \pm 0.0007$ \\

Node Level + Zero Initialization 
& $\mathbf{0.7310 \pm 0.0027}$
& $\mathbf{0.9130 \pm 0.0010}$ \\
\bottomrule
\end{tabular}

\caption{Ablation study evaluating the contribution of global molecular descriptors to ChEBI classification. }
\label{tab:chebi_global_descriptors}

\end{table*}

The results from Table~\ref{tab:chebi_global_descriptors} show that zero initialization outperforms the use of RDKit-derived molecule descriptors for graph node initialization for ChEBI. Specifically, replacing the molecular descriptors with zeros improves Macro-F1 from 0.7174 to 0.7310. These improvements suggest that the global molecular descriptors do not provide additional discriminative information for this task and may even introduce irrelevant or redundant information that negatively affects classification performance.

One possible explanation for these results is the nature of the ChEBI classification task, which is strongly associated with the presence and combination of specific atoms and functional groups. Consequently, global molecular descriptors extracted from RDKit may provide limited additional discriminative information for distinguishing between classes. Instead of relying on predefined global descriptors, the model may benefit from learning its own global molecular representation by aggregating and combining information from different parts of the graph and integrating it at the graph node during message passing. This allows the model to construct a task-specific global representation based on the underlying atom-level and functional-group-level features.

As discussed earlier, the use of RDKit-derived global molecular descriptors is treated as a hyperparameter choice, depending on whether these descriptors provide relevant information for the classification task at hand. Although these descriptors do not improve classification performance on ChEBI, they prove beneficial for most of the MoleculeNet classification tasks than the zero-initialized setting, based on our experiments. This suggests that the usefulness of global molecular descriptors is dataset  and task-dependent, highlighting the importance of evaluating their contribution for each classification setting.


Following demonstrating that the zero initialization of the graph node yields better performance than initializing it with RDKit molecular descriptors, we conduct a further ablation study to investigate the individual contributions of the chemical properties associated with different node types. In this study, the graph node remains zero-initialized, and we evaluate two variants of our augmented model, while retaining \textit{Node Level} property for all nodes:

\begin{enumerate}
    \item \textbf{Atom Properties (AP):} Initializing chemical properties for atom nodes only.
    
    \item \textbf{Functional Group Properties (FGP):} Initializing chemical properties for functional group nodes only.
    
    
    
    
\end{enumerate}

As a reference or a baseline for this ablation study, we also evaluate a variant denoted as \textbf{NL}, in which all node types are initialized only with the \textit{Node Level} property, while the remaining feature dimensions are set to zero. This configuration enables the model to distinguish between different node types without providing any additional node-type-specific chemical information. To further assess the importance of the \textit{Node Level} property when combined with chemical features, we also evaluate a variant \textbf{AllProps--NL} in which all chemical properties are initialized as usual, except for the \textit{Node Level} property, which is set to zero. This comparison allows us to isolate the contribution of the \textit{Node Level} property to the overall classification performance.

\begin{table*}[h]
\centering

\begin{tabular}{lcc}
\toprule
\textbf{Property Configuration} & \textbf{Macro-F1} & \textbf{Micro-F1} \\
\midrule

NL
& $0.5343 {\scriptstyle \pm 0.0010}$
& $0.8359 {\scriptstyle \pm 0.0011}$ \\

AP
& $0.7061 {\scriptstyle \pm 0.0018}$
& $0.9048 {\scriptstyle \pm 0.0020}$ \\

FGP
& $0.6621 {\scriptstyle \pm 0.0045}$
& $0.8860 {\scriptstyle \pm 0.0004}$ \\






AllProps--NL
& $0.7311 {\scriptstyle \pm 0.0019}$
& $0.9113 {\scriptstyle \pm 0.0014}$ \\

All Properties (Zero Initialized in Table~\ref{tab:chebi_global_descriptors})
& $\textbf{0.7310} {\scriptstyle \pm 0.0027}$
& $\textbf{0.9130} {\scriptstyle \pm 0.0010}$ \\

\bottomrule
\end{tabular}%

\caption{Ablation study of node-type-specific chemical property initialization on the validation set of the ChEBI dataset. All variants use 2.5M GNN parameters and 774K classifier parameters.}
\label{tab:property_initialization_ablation}
\end{table*}

The results in Table~\ref{tab:property_initialization_ablation} show that introducing node-type-specific chemical properties, either at the atom-level or the functional-group-level, improves classification performance compared to the reference `NL' variant. This suggests that providing chemically meaningful, node-type-specific information benefits the classification task. In particular, the `NL' variant, which provides only node-type information without any additional chemical properties, achieves the lowest performance among all configurations, further highlighting the importance of enriching nodes with chemically informative features

Furthermore, the `AP' variant achieves better performance than the `FGP' variant. One possible explanation is that the identity of a functional group can be partially inferred from the chemical properties of its constituent atoms but specific properties of constituent atoms cannot be determined from associated functional group alone. However, combining both atom-level and functional-group-level properties in `All Properties' and `AllProp-NL' variants outperform the individual property configurations, suggesting that atom-level and functional-group-level properties provide complementary information that benefits the classification task.

Finally, comparing the `AllProps--NL' and `All Properties'  variants, we observe no statistically significant difference in classification performance. This suggests that explicitly providing the \textit{Node Level} feature, which distinguishes between atom, functional group, and graph nodes, may not be necessary, as it does not substantially affect classification performance when node-type-specific chemical properties are already available. A plausible hypothesis is that the model can implicitly infer the node type from the initialized chemical properties, making the explicit \textit{Node Level} feature largely redundant.



In Table~\ref{tab:shapley_props}, we attribute the overall gain from `NL' to `All Properties' to the atom (AP) and functional group (FGP) property groups using Shapley values~\cite{shapley1953value}, which average the marginal contribution of each group over both orders in which the groups can be added.
Such averaging is necessary because the contributions are not additive: the interaction between AP and FGP is negative ($-10.29$ points in Macro-F1 and $-4.19$ points in Micro-F1), i.e., the two groups encode partly redundant information.
This is chemically plausible, since the identity of a functional group is partly determined by the properties of its constituent atoms.
Nevertheless, each group still improves performance when added to the other, indicating that they also carry complementary information.

\begin{table*}[h]
\centering

\begin{tabular}{lcccc}
\toprule
\multirow{2}{*}{\textbf{Property Group}} &
\multicolumn{2}{c}{\textbf{Macro-F1}} &
\multicolumn{2}{c}{\textbf{Micro-F1}} \\
\cmidrule(lr){2-3} \cmidrule(lr){4-5}
& \textbf{Points} & \textbf{Share} & \textbf{Points} & \textbf{Share} \\
\midrule

AP (atom nodes)
& $+12.03 {\scriptstyle \pm 0.28}$
& 61.2\%
& $+4.79 {\scriptstyle \pm 0.13}$
& 62.2\% \\

FGP (FG nodes)
& $+7.64 {\scriptstyle \pm 0.28}$
& 38.8\%
& $+2.92 {\scriptstyle \pm 0.13}$
& 37.8\% \\

\midrule

\textbf{Total gain}
& \textbf{+19.67}
& 100\%
& \textbf{+7.71}
& 100\% \\

\bottomrule
\end{tabular}

\caption{Shapley decomposition of the performance gain from `NL' to `All Properties' in Table~\ref{tab:property_initialization_ablation}. }
\label{tab:shapley_props}

\end{table*}

\subsection{Molecular Graph Augmentation}
\label{subsec:ablation_graph_aug}
    In this section, we describe the chemically meaningful graph augmentation schemes investigated in this work, which augment the molecular graph with functional group nodes and/or a graph-level node. These augmentation strategies are evaluated to assess their impact on classification performance relative to the baseline model.

    All augmentation variants investigated in this section share the same experimental setup, which is deliberately kept constant so that performance differences can be attributed to the graph structure alone. The nodes representing \textbf{atoms} and the edges representing \textbf{chemical bonds} are initialized using the specific properties defined in Table~\ref{tab:basefeatures}. The \textbf{artificial nodes} (corresponding to functional groups and the graph node), in contrast, are initialized with a vector of 161 zeros, matching the total number of atom features, and the \textbf{additional edges} (those between FG nodes and atom nodes, between FG nodes, and connecting the graph node) with a vector of 8 zeros, matching the total number of bond features. We also employ standard graph pooling throughout. In this way, the effects of chemical property initialization and node-type-based graph pooling are held constant; they are evaluated separately in Sections~\ref{subsec:ablation_props} and~\ref{subsec:ablation_pooling}.

 \medskip       
    The study explores the following five variants:
    
    \begin{enumerate}
        \item \textbf{GwA} (Graph node with Atoms):  
        \label{itm:WGN_Only}
        This variant augments the molecular graph with a single graph-level node, which is directly connected to \textbf{all atom nodes} in the molecule (see Fig.~\ref{fig:WGN_Only}).
        
        \begin{figure}[h!]
        \centering
        \begin{subfigure}[t]{0.30\textwidth}
            \centering
            \includegraphics[width=\linewidth]{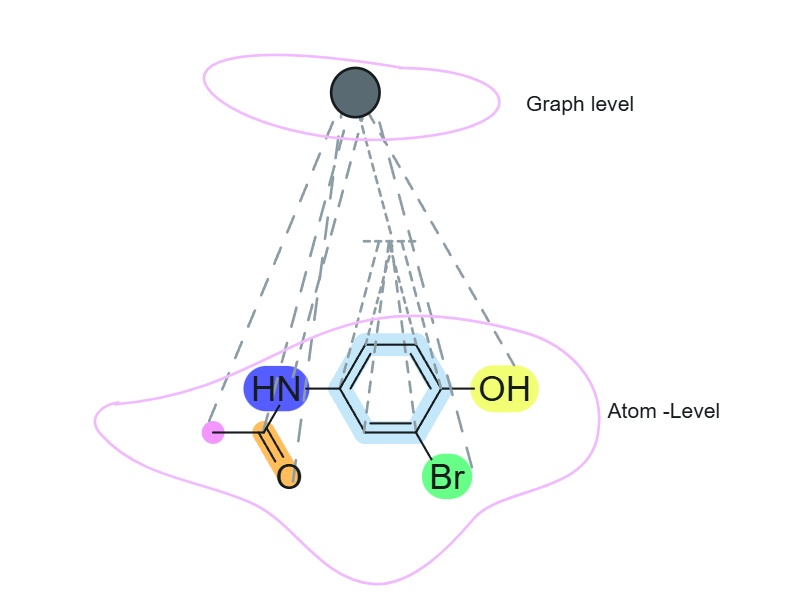}
            \caption{GwA}
            \label{fig:WGN_Only}
        \end{subfigure}
        \hfill
        \begin{subfigure}[t]{0.33\textwidth}
            \centering
            \includegraphics[width=\linewidth]{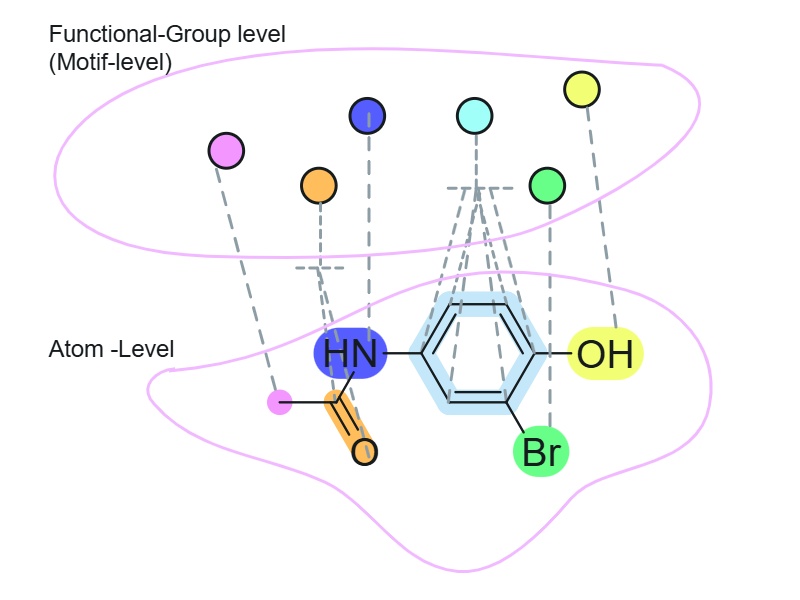}
            \caption{FGwA}
            \label{fig:WFGN}
        \end{subfigure}
        \label{fig:graphaug1}
        \hfill
        \begin{subfigure}[t]{0.33\textwidth}
            \centering
            \includegraphics[width=\linewidth]{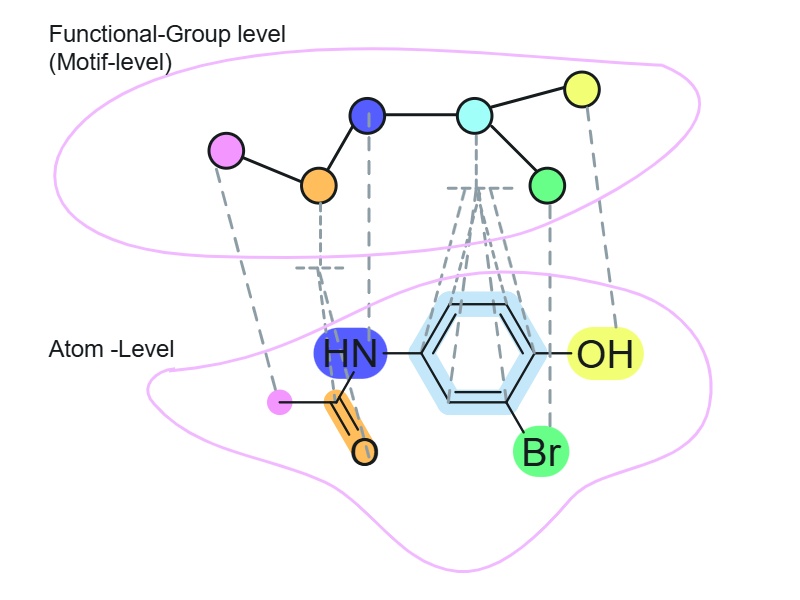} 
            \caption{FGwA+E}
            \label{fig:WFGN_WFGE}
        \end{subfigure}

        \caption{Graph Augmentations: \textbf{Left}: GwA, \textbf{Center}: FGwA, \textbf{Right}: FGwA+E }

        \end{figure}
        
        \item \textbf{FGwA} (FG nodes with Atoms):  
        \label{itm:WFGN}
        Here, a separate \textbf{artificial node} is added for each detected functional group. Each of these new nodes is connected to \textbf{all atom nodes} that belong to its corresponding functional group (e.g., all atoms in a ring are connected to the ring’s node) (see Fig.~\ref{fig:WFGN}). Note that in this variant there are \textbf{no edges between FG nodes}. 
        
        \item \textbf{FGwA+E} (FG nodes with Atoms, with Edges between functional group nodes):  
        \label{itm:WFGN_WFGE}
        Extending the FGwA configuration, this variant also introduces \textbf{edges between the functional group nodes}. An edge is added between two functional group nodes if a bond exists between any of the atoms belonging to the respective groups (see Fig.~\ref{fig:WFGN_WFGE}).

        \item \textbf{FGwA+GwFG} (FG nodes with Atoms, Graph node with FG nodes):  
        \label{itm:WFGN_NFGE_WGN}
        Based on the FGwA configuration, this setup adds a graph-level node that connects to all functional group nodes, and there are no edges between the functional group nodes (see Fig.~\ref{fig:WFGN_NFGE_WGN}).
        
        \begin{figure}[h!]
        \centering
        \begin{subfigure}[t]{0.31\textwidth}
            \centering
            \includegraphics[width=\linewidth]{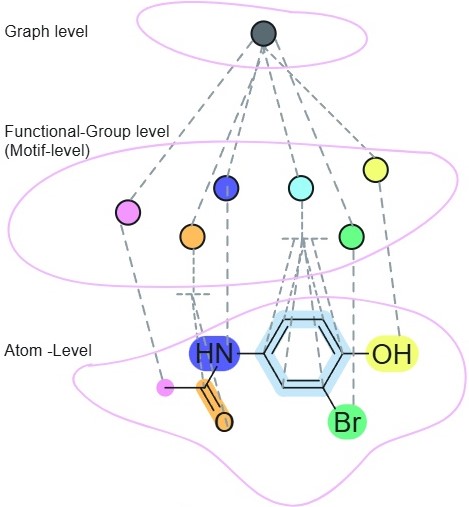}
            \caption{FGwA+GwFG}
            \label{fig:WFGN_NFGE_WGN}
        \end{subfigure}
        \hspace{0.05\textwidth}
        \begin{subfigure}[t]{0.48\textwidth}
            \centering
            \includegraphics[width=\linewidth]{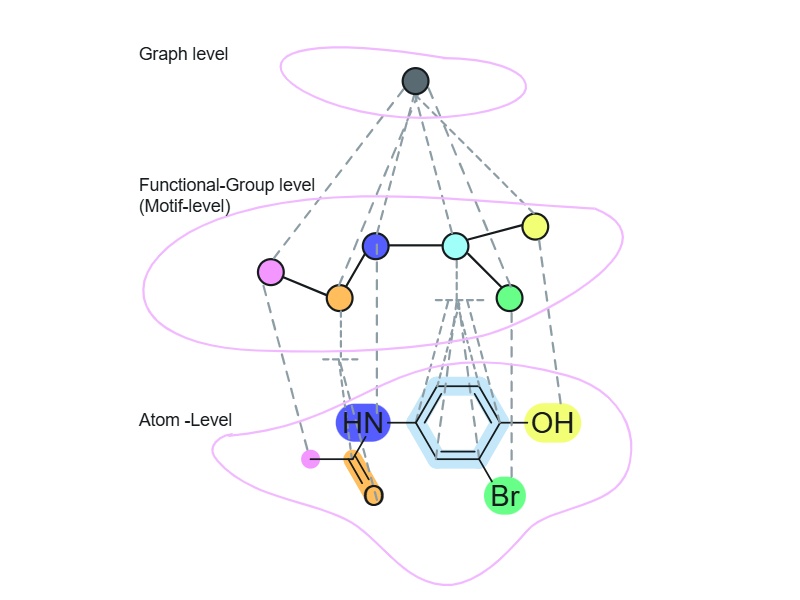}
            \caption{FGwA+E+GwFG}
            \label{fig:WFGN_WFGE_WGN}
        \end{subfigure}
        \caption{Graph Augmentations: \textbf{Left}: FGwA+GwFG, \textbf{Right}: FGwA+E+GwFG }
        \label{fig:graphaug3}
        \end{figure}
        \item \textbf{FGwA+E+GwFG} (FG nodes with Atoms, with Edges between functional group nodes,  Graph node with FG nodes):  
        \label{itm:WFGN_WFGE_WGN}
        Expanding upon FGwA+E, this configuration further incorporates a global graph-level node connected to all functional group nodes (see Fig.~\ref{fig:WFGN_WFGE_WGN}).  
    \end{enumerate}

A key question that arises for the \textbf{FGwA+E+GwFG} augmentation variant is whether connecting the graph node \textbf{exclusively through the FG nodes} enables the model to learn more effective representations compared to other possible connection schemes. To address this, we also explored all feasible connection configurations between the atoms, FG nodes and the graph node. Specifically, the following variants investigate alternative connection strategies in which the graph node is linked either to all nodes or solely to atom nodes, rather than being connected exclusively to the FG nodes as in the hierarchical design proposed in HiMol~\cite{zang2023hierarchical}.

\begin{enumerate}
    \item \textbf{GwA+FGwA} (Graph node with Atoms, FG nodes with Atoms): The graph node is connected exclusively to the \textbf{atom nodes}. The FG nodes are connected only to their respective atom nodes, and there are \textbf{no direct connections} between any FG nodes. 

    \item \textbf{GwA+FGwA+E} (Graph node with Atoms, FG nodes with Atoms, with Edges between functional group nodes): Similar to the previous variant, the graph node is connected only to the \textbf{atom nodes}. The FG nodes are connected to their respective atom nodes, but in this case, there \textbf{are connections} between the FG nodes (see the right part of Fig.~\ref{fig:mol_to_aug_mol}).

    \item \textbf{FGwA+GwAFG} (FG nodes with Atoms, Graph node with Atoms and FG nodes): The graph node is connected to \textbf{all nodes} (both atom nodes and FG nodes). The FG nodes are connected to their respective atom nodes, and there are \textbf{no direct connections} between any FG nodes.

    \item \textbf{FGwA+E+GwAFG} (FG nodes with Atoms, with Edges between functional group nodes, Graph node with Atoms and FG nodes): The graph node is connected to \textbf{all nodes} (both atom nodes and FG nodes). The FG nodes are connected to their respective atom nodes, and there \textbf{are connections} between the FG nodes.

\end{enumerate}

\begin{table*}[h]
\centering

\begin{tabular}{lcc}
\toprule
\textbf{Method} & \textbf{Macro-F1} & \textbf{Micro-F1} \\
\midrule

Baseline
& $0.6661 {\scriptstyle \pm 0.0048}$
& $0.8876 {\scriptstyle \pm 0.0015}$ \\

\midrule

GwA
& $\textcolor{second}{\textbf{0.6989} {\scriptstyle \pm 0.0019}}$
& $\textcolor{second}{\textbf{0.9033} {\scriptstyle \pm 0.0014}}$ \\

FGwA
& $0.6757 {\scriptstyle \pm 0.0030}$
& $0.8897 {\scriptstyle \pm 0.0008}$ \\

FGwA+E
& $0.6789 {\scriptstyle \pm 0.0022}$
& $0.8921 {\scriptstyle \pm 0.0011}$ \\

FGwA+GwFG
& $0.6954 {\scriptstyle \pm 0.0017}$
& $0.8994 {\scriptstyle \pm 0.0020}$ \\

FGwA+E+GwFG
& $0.6948 {\scriptstyle \pm 0.0019}$
& $0.9004 {\scriptstyle \pm 0.0008}$ \\

\midrule

GwA+FGwA
& $0.6975 {\scriptstyle \pm 0.0008}$
& $0.9029 {\scriptstyle \pm 0.0007}$ \\

GwA+FGwA+E
& $\textcolor{best}{\textbf{0.7034} {\scriptstyle \pm 0.0041}}$
& $\textcolor{best}{\textbf{0.9036} {\scriptstyle \pm 0.0011}}$ \\

FGwA+GwAFG
& $0.6947 {\scriptstyle \pm 0.0010}$
& $0.9021 {\scriptstyle \pm 0.0012}$ \\

FGwA+E+GwAFG
& $0.6979 {\scriptstyle \pm 0.0030}$
& $0.9030 {\scriptstyle \pm 0.0014}$ \\

\bottomrule
\end{tabular}%

\caption{Validation classification performance for various graph augmentations on the ChEBI dataset.
All configurations use 2.5M GNN parameters and 774K classifier parameters.
The best and second-best results are highlighted in blue and red, respectively.}
\label{tab:ablation_study}
\end{table*}

\begin{table*}[h]
\centering

\begin{tabular}{lcc}
\toprule
\textbf{Method} & \textbf{Tox21} & \textbf{ToxCast} \\
\midrule
Baseline          & $0.7446 {\scriptstyle \pm 0.0023}$ & $0.6588 {\scriptstyle \pm 0.0016}$ \\
\midrule

GwA               & $0.7569 {\scriptstyle \pm 0.0034}$ & $0.6743 {\scriptstyle \pm 0.0020}$ \\
FGwA               & $0.7421 {\scriptstyle \pm 0.0023}$ & $0.6613 {\scriptstyle \pm 0.0024}$ \\
FGwA+E             & $0.7510 {\scriptstyle \pm 0.0066}$ & $0.6629 {\scriptstyle \pm 0.0052}$ \\
FGwA+GwFG           & $0.7495 {\scriptstyle \pm 0.0026}$ & $0.6698 {\scriptstyle \pm 0.0021}$ \\
FGwA+E+GwFG         & $0.7526 {\scriptstyle \pm 0.0027}$ & $0.6692 {\scriptstyle \pm 0.0024}$ \\

\midrule
GwA+FGwA
& $0.7663 {\scriptstyle \pm 0.0074}$
& $\textcolor{best}{\mathbf{0.6904}} {\scriptstyle \pm 0.0023}$ \\

GwA+FGwA+E
& $\textcolor{best}{\mathbf{0.7719}} {\scriptstyle \pm 0.0047}$
& $0.6822 {\scriptstyle \pm 0.0012}$ \\

FGwA+GwAFG
& $\textcolor{best}{\mathbf{0.7719}} {\scriptstyle \pm 0.0018}$
& $\textcolor{second}{\mathbf{0.6865}} {\scriptstyle \pm 0.0018}$ \\

FGwA+E+GwAFG
& $0.7706 {\scriptstyle \pm 0.0016}$
& $0.6806 {\scriptstyle \pm 0.0039}$ \\

\bottomrule
\end{tabular}

\caption{Validation ROC-AUC of the graph augmentation ablation study on the Tox21 and ToxCast datasets.
All configurations use 2.4M GNN parameters and 6.2K and 316K classifier parameters for Tox21 and ToxCast, respectively.
Best and second-best results are highlighted in blue and red, respectively.}
\label{tab:tox_aug_ablation_results}

\end{table*}

We also conduct this ablation study on Tox21 and ToxCast to assess whether the best-performing augmentation scheme identified on ChEBI generalizes to other datasets. We select these benchmarks because they combine relatively large sample sizes (approximately 7,823 for Tox21 and 8,597 for ToxCast) with multiple classification tasks (12 and 617, respectively). In contrast, the other four MoleculeNet datasets contain approximately 1,500 samples each and have only one or two classification tasks, except SIDER, which has 27. Given that the validation set comprises 10\% of the data, these smaller datasets may comparatively provide less reliable estimates for comparing augmentation schemes. Tox21 and ToxCast therefore offer a more suitable setting for evaluating augmentation strategies across diverse classification tasks.

From the results shown in Tables~\ref{tab:ablation_study} and~\ref{tab:tox_aug_ablation_results}, we can see that the \textbf{GwA} variant yields an average performance improvement of $\mathbf{1.6}$ percentage points / $\mathbf{3.3}$ percentage points for ChEBI (micro- / macro-F1) and $\mathbf{1.2}$ percentage points and $\mathbf{1.5}$ percentage points for Tox21 and ToxCast (ROC-AUC), respectively, over the baseline model (non-augmented GATv2 model),
achieved solely by introducing a global node connected to all atoms, without any change in model size. This improvement aligns with existing literature \cite{sanchez-lengeling2021a,gilmer2017neural,chen2019graph,zang2023hierarchical}, which suggests that the graph node effectively acts as a \textbf{shortcut} for efficient information transfer between distant atoms, functions as a global state that all atoms can read from and write to, and allows the model to store and learn a comprehensive \textbf{global-level molecular representation}.

The \textbf{FGwA} variant, which only introduces functional group (FG) nodes, performs better than the baseline on ChEBI and ToxCast, but slightly underperforms the baseline on Tox21. In all three datasets, it is surpassed by `GwA'. However, once \textbf{edges are introduced between the FG nodes} in the \textbf{FGwA+E} variant, we observe a minor performance gain  over `FGwA' on all three datasets. This outcome indicates that for the model to effectively mine the implicit motif-level domain knowledge, a defined \textbf{affiliation or relationship between the motif-level nodes is necessary}. For example, consider the molecule of salicylic acid. While the hydroxyl ($\text{-OH}$) and carboxylic acid ($\text{-COOH}$) groups are polar and readily form hydrogen bonds with water, the benzene ring ($\text{C}_6\text{H}_4$) component is hydrophobic and non-polar. The structural relationship between these functional groups, captured by the FG edges, is crucial for determining the molecule's overall characteristics.


As discussed above, establishing relationships between functional group (FG) nodes can potentially improve performance. Although FG nodes without direct connections can still communicate indirectly through paths involving atom nodes, such communication may be less effective when the paths are long. In a $k$-layer message-passing GNN, information can propagate across at most $k$ hops, meaning that FG nodes separated by more than $k$ hops cannot exchange information within a single forward pass. This limitation, known as under-reaching~\cite{alon2020bottleneck}, can prevent effective communication between distant functional groups. Furthermore, even when such paths fall within the receptive field, over-squashing~\cite{alon2020bottleneck} may still limit the effective communication of information between FG nodes, as information from multiple distant nodes must be compressed into fixed-dimensional representations along the intervening paths, favoring immediate neighbors. Introducing direct edges between FG nodes, or connecting them through a graph-level node, can provide shorter and simpler communication routes and potentially alleviate both limitations.

In the \textbf{FGwA+GwFG} variant, although no direct edges connect FG nodes, the graph-level node may facilitate communication between them, providing a potential explanation for its performance. However, the ablation results across all three datasets show that neither \textbf{FGwA+GwFG}, which corresponds to the augmentation scheme used in HiMol~\cite{zang2023hierarchical}, nor \textbf{FGwA+E+GwFG} outperforms the \textbf{GwA} variant, which consists of a global node directly connected to all atom nodes without any FG nodes. This finding suggests that introducing FG nodes does not necessarily provide additional benefits when they function as a dedicated \textbf{motif layer} between the atom nodes and the graph-level node.

More specifically, this motif layer introduces an additional level of abstraction: atom-level information is first aggregated through the FG nodes before reaching the graph-level node, while information from the graph-level node is relayed back to the atoms through their corresponding FG nodes. Although this design enables information to be represented at the motif level, it may also constrain the graph-level node's ability to access rich, fine-grained atom-level information \textbf{directly} and effectively capture it. For tasks in which global molecular properties are important, this additional abstraction may be disadvantageous, potentially explaining the performance degradation of both FG-based variants relative to \textbf{GwA} across all three datasets. Moreover, with only four message-passing layers, routing global information through the FG nodes doubles the path length: information from one atom reaches another atom via the graph-level node after two hops in \textbf{GwA}, but only after four hops in \textbf{FGwA+GwFG} and \textbf{FGwA+E+GwFG}, i.e., not before the last layer.

The results for the remaining augmentation variants further support this interpretation. In the \textbf{GwA+FGwA+E} and \textbf{GwA+FGwA} variants, the graph-level node remains directly connected to the atom nodes, as in \textbf{GwA}, while the FG nodes form a separate layer connected to their corresponding atoms rather than serving as an intermediary between the atom and graph-level nodes. This configuration preserves the performance benefits of direct atom-to-graph connectivity while incorporating the additional representations provided by FG nodes. Consequently, \textbf{GwA+FGwA+E} outperforms \textbf{GwA} across all three datasets. Similarly, the \textbf{FGwA+GwAFG} and \textbf{FGwA+E+GwAFG} variants, in which the graph-level node is directly connected to all other nodes, including the FG nodes, outperform \textbf{GwA} on Tox21 and ToxCast, but not on ChEBI.

\section{Discussion}\label{sec:discussion}

Among the augmentation variants investigated in the ablation study in Section~\ref{subsec:ablation_graph_aug}, \textbf{GwA+FGwA+E} achieves the best performance on ChEBI. On Tox21, \textbf{GwA+FGwA+E} ties with \textbf{FGwA+GwAFG} for the best result, whereas \textbf{GwA+FGwA} achieves the best result on ToxCast. These configurations differs from the arrangement used in HiMol~\cite{zang2023hierarchical}, where the graph-level node is connected to the functional group nodes and no edges are introduced between functional group nodes. Our ablation results show that connecting the graph-level node directly to atom nodes, rather than exclusively through functional group nodes, yields a substantial performance improvement. In contrast, introducing or removing edges between functional group nodes has a negligible effect on performance in the presence of a graph node. This observation is consistent with the discussion provided by the HiMol authors in their response to Question 2 of the peer-review sheet included in the supplementary information.

Although \textbf{GwA+FGwA+E} achieves the best performance on ChEBI among the evaluated augmentation configurations, the average improvement over the \textbf{GwA} variant is only approximately half a percentage point when FG nodes are introduced.  Combined with the property initialization ablation results for ChEBI in Section~\ref{subsec:ablation_props} (Table~\ref{tab:property_initialization_ablation}), these findings suggest that introducing FG nodes alone provides limited additional benefit. To obtain greater improvements, FG nodes need to be enriched with functional-group-specific chemical properties that enable them to contribute meaningful motif-level information to the learned molecular representation.

In the ablation study presented in Section~\ref{subsec:ablation_props}, we also demonstrate that initializing each node type with its corresponding node-type-specific chemical properties, yields the best classification performance. These results suggest that providing chemically meaningful information at each granularity level of the augmented molecular representation allows the model to exploit complementary information from atom nodes, functional group nodes. As discussed earlier, the choice between initializing graph nodes with RDKit molecular descriptors and zero initialization remains a hyperparameter that depends on the underlying classification task.
Furthermore, when node-type-specific chemical properties are employed for initialization, the contribution of the \textit{Node Level} property becomes less pronounced. A plausible hypothesis being that model may implicitly learn to distinguish type of node based on their respective node-type-specific property initialization. 

Overall, based on the results observed in the ChEBI studies, we conclude that node-type-based graph pooling provides the smallest performance improvement among the components investigated in our ablation studies. While separating the representations according to node type provides a modest benefit over standard pooling, the improvement is considerably smaller than that obtained from molecular graph augmentation and node-type-specific chemical property initialization. However, as discussed previously, a key motivation behind node-type-based pooling is to expose the classifier head to molecular representations at different levels of granularity.  By keeping these representations separate, \textbf{AMGPool} allows the classifier to learn which levels of molecular information are most relevant for predicting a particular downstream task. The relative importance of these representations may vary across datasets depending on the underlying prediction task. For instance, atom-level and functional-group-level information are particularly important for classifying molecules according to the ChEBI ontology, whereas global molecular information may play a more prominent role in datasets such as BBBP. Thus, rather than imposing a fixed aggregation of information across molecular granularities as in standard pooling, AMGPool provides the classifier with the flexibility to leverage the most informative representations for each task.

\section{Class-wise Analysis}\label{sec2}\label{sec:classwise_f1_score_analysis}

In Section~\ref{subsec:chebi_eval}, we have shown that the macro-F1 on the ChEBI dataset increases by nearly 8 percentage points when comparing the augmented graph architecture against the baseline configuration corresponding to GATv2 architecture (see Table~\ref{tab:model_comparison}).
This raises the question: Is this gain distributed equally across all classes? Or are there ChEBI classes on which the augmentation approach leads to either larger gains or lower gains / losses? This is analyzed on a class-by-class basis to demonstrate the practical benefits of the proposed augmentation approach. Specifically, we examine the F1 scores of ChEBI chemical classes that (i) show improvement over the baseline (see Subsection~\ref{subsec:analysis_improvement}), (ii) show no significant change (see Subsection~\ref{subsec:analysis_no_improvment}), and (iii) show deteriorated performance compared to the baseline (see Subsection~\ref{subsec:analysis_degradation}).

Here, the \textbf{baseline} and \textbf{augmented} models are GATv2 architectures without and with the augmented graph architecture, respectively (see Table~\ref{tab:model_comparison}). The analysis is performed on the \textbf{test partition} of the dataset. For simplicity, we present the analysis using the results from a \textbf{single trained instance} of the baseline and augmented models, rather than averaging across multiple training runs.

\subsection{Model Comparison: Improvement over Baseline}
\label{subsec:analysis_improvement}
In this subsection, we compare our augmented model with the baseline for classes that exhibit improved performance. This set includes the majority of the 1,509 ChEBI classes:

\begin{itemize}[noitemsep]
    \item \textbf{Number of classes with $\ge 1\%$ improvement}: 1,005 classes
    \item \textbf{Number of classes with $\ge 10\%$ improvement}: 444 classes
\end{itemize}

\begin{table*}[h!]
\centering
\begin{tabular}{lcc}
\toprule
\textbf{ChEBI Classes} & \textbf{Baseline} & \textbf{Ours} \\
\midrule
CHEBI:63394 - ketoaldonic acid derivative & 0.2308	& 0.8661 \\
CHEBI:28802 - flavonols & 0.4286 & 0.9565 \\
CHEBI:83139 - long-chain fatty acyl-CoA(4-) & 0.0769 & 0.5366 \\
CHEBI:59268 - amino pentasaccharide & 0 & 0.8125 \\
CHEBI:27096 - trichlorobenzene & 0 & 0.6667 \\
\bottomrule
\end{tabular}
\caption{Examples of classes on which our model performs significantly better than the baseline.}
\label{tab:anl_improvement}
\end{table*}

As shown in Table~\ref{tab:anl_improvement}, our augmented model demonstrates a substantial improvement over the baseline, particularly for classes that the baseline either failed to predict or only partially recognized. As an example, consider \textit{ketoaldonic acid derivative} (CHEBI:63394), which is defined as ``A monosaccharide derivative that is formally obtained from a ketoaldonic acid''. The baseline achieves an F1 score of 0.2308 on this class (TP = 15, FP = 2, FN = 98), whereas our augmented model achieves 0.8661 (TP = 110, FP = 31, FN = 3). The augmented model thus recovers almost all of the missed positives (FN drops from 98 to 3), at the cost of additional false positives.

\begin{figure}[h!]
    \centering
    \begin{subfigure}[t]{0.25\linewidth}
        \centering
        \includegraphics[width=\linewidth]{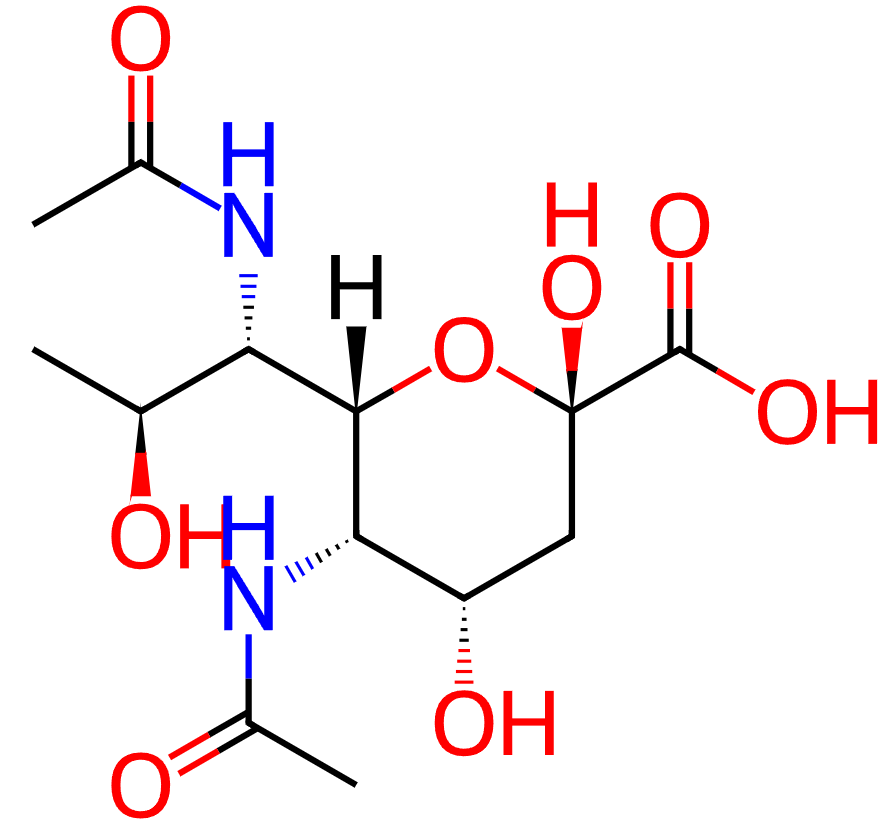}
        \caption{Molecular graph}
        \label{fig:chebi_63281_mol}
    \end{subfigure}
    \hfill
    \begin{subfigure}[t]{0.65\linewidth}
        \centering
        \includegraphics[width=\linewidth]{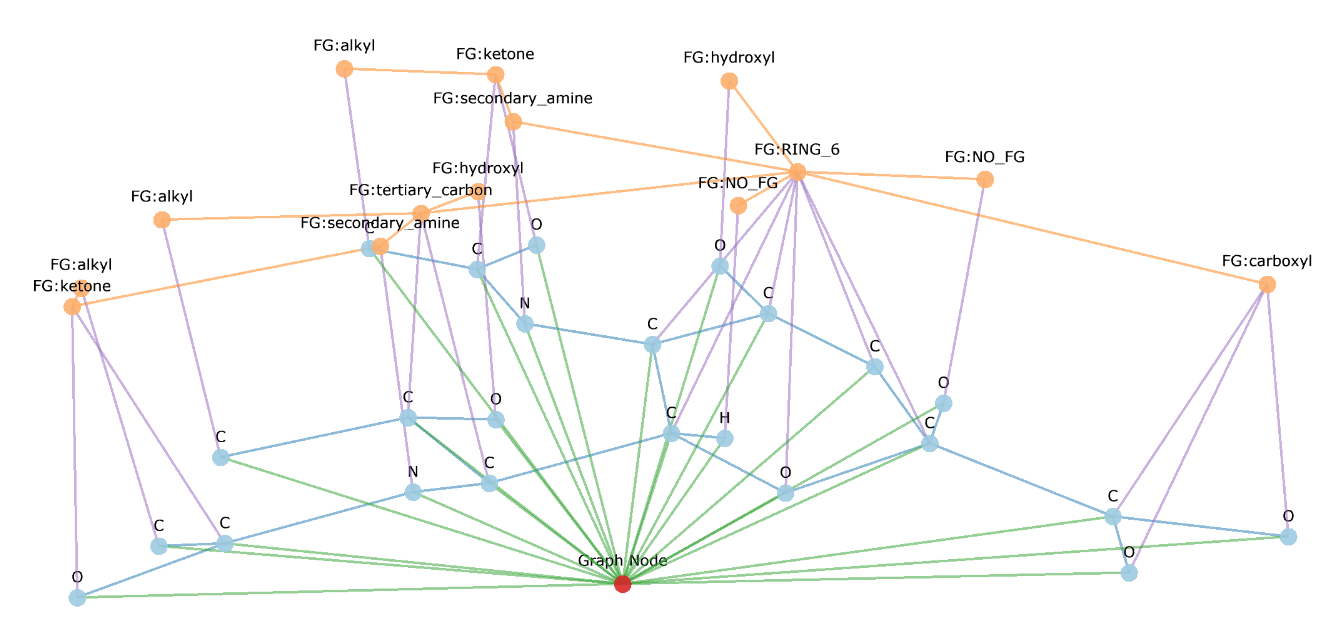}
        \caption{Augmented graph}
        \label{fig:chebi_63281_aug}
    \end{subfigure}
    
    \caption{Molecular graph of \textit{pseudaminic acid} and the corresponding augmented graph used by the GNN.}
    \label{fig:chebi_63281}
\end{figure}

For a hypothesis on why the augmented model works well on this class, consider the molecule \textit{pseudaminic acid} (CHEBI:63281), one of the positive samples. A visual inspection of its molecular and augmented graphs (see Figure~\ref{fig:chebi_63281}) reveals that several relevant functional groups are explicitly represented in the augmented graph through artificial nodes: the central hemiketal ring and the carboxylic acid group. This might have made it possible for the model to recognize the molecule as a ketoaldonic acid derivative. Moreover, the classification requires combining information from several parts of the graph (e.g., the anomeric carbon at position C-2, which is needed for the ``ketoaldonic acid'' part of the classification, and the acetamido groups at positions C-5 and C-7, which justify the ``derivative'' part). Here, the global node might have helped to integrate these pieces of information.

\subsection{Model Comparison: No Improvement over Baseline}
\label{subsec:analysis_no_improvment}

In this subsection, we examine the classes for which the augmented model demonstrates no significant performance improvement over the baseline model.

\begin{itemize}[noitemsep]
    \item \textbf{Number of classes with exactly the same F1 score as the baseline:} 118
    \item \textbf{Number of classes with an absolute F1-score difference of less than 1\%:} 221
\end{itemize}

\noindent These classes can be broadly grouped into three categories:

\textbf{(i) Trivial classes:} For these classes, both models achieve perfect performance, leaving no room for further improvement. Specifically, there are \textbf{34 classes} for which both models attain a perfect F1 score of 1.0. For example, molecules belonging to the \textit{chromium molecular entity} (CHEBI:23237) class can be readily identified by the presence of chromium atoms. 

\vspace{1em}
\textbf{(ii) Classes that are difficult to learn:} For these classes, both models obtain an F1 score of 0, indicating that neither model successfully identifies the corresponding molecules. There are \textbf{13 such classes}. For example, the limited availability of training instances may contribute to the difficulty of learning the \textit{semisynthetic derivative} (CHEBI:72588) class. In contrast, the \textit{f-block molecular entity} (CHEBI:33677) class lacks a well-defined structural characterization, potentially making it difficult to learn from molecular representations.

\vspace{1em}
\textbf{(iii) Classes with intermediate performance:} For the remaining \textbf{174 classes}, the models achieve intermediate F1 scores, but the augmented model exhibits little to no improvement over the baseline. This suggests that incorporating additional molecular information does not necessarily lead to better classification performance across all classes. Examples of such classes are presented in Table~\ref{tab:chebi_no_improvement}.

\begin{table*}[h!]
\centering 

\begin{minipage}[t]{0.48\textwidth}
\centering
\resizebox{\linewidth}{!}{%
    \begin{tabular}{lcc}
        \toprule
        \textbf{ChEBI Classes} & \textbf{Baseline} & \textbf{Ours} \\
        \midrule
        CHEBI:72588 - semisynthetic derivative & 0 & 0 \\
        CHEBI:33677 - f-block molecular entity & 0 & 0 \\   
        CHEBI:23237 - chromium molecular entity & 1.0	& 1.0 \\
        CHEBI:33916 - aldopentose &	1.0 & 1.0 \\
        CHEBI:91007 - aromatic carboxylate & 0.8000 & 0.7907 \\ 
        CHEBI:25830 - p-quinones & 0.7333	& 0.7381 \\
        CHEBI:24360 - glycerophosphoglycerols & 1.0	& 0.9925 \\

        \bottomrule
    \end{tabular}%
}
\vspace{0.5em} 
\captionof{table}{No improvement over the baseline.}
\label{tab:chebi_no_improvement}
\end{minipage}
\hfill
\begin{minipage}[t]{0.48\textwidth}
\centering
\resizebox{\linewidth}{!}{%
    \begin{tabular}{lcc}
        \toprule
        \textbf{ChEBI Classes} & \textbf{Baseline} & \textbf{Ours} \\
        \midrule
        CHEBI:25996 - phenylhydrazines & 0.7500	& 0	 \\
        CHEBI:64711 - purine nucleotide-sugar & 0.8889 & 0.4	 \\
        CHEBI:59869 - L-$\alpha$-a.a.\ zwitterion & 0.24 &	0	 \\
        CHEBI:4194 - D-hexose & 0.5263 &0.1667 \\
        CHEBI:17608 - D-aldohexose  & 0.6000 &	0.1667 \\
        \bottomrule
    \end{tabular}%
}
\vspace{0.5em} 
\captionof{table}{Worse performance than the baseline.}
\label{tab:chebi_worse_performance}
\end{minipage}

\end{table*}

\subsection{Model Comparison: Worse Performance than Baseline}
\label{subsec:analysis_degradation}

In this subsection, we examine classes that exhibit significant performance degradation compared to the baseline. 

\begin{itemize}[noitemsep]
    \item \textbf{Number of classes with performance degradation $\ge 1\%$}: 283 classes
    \item \textbf{Number of classes with performance degradation $\ge 10\%$}: 86 classes
\end{itemize}

The degradation on these 283 classes suggests that, although the functional group augmentation benefits a majority of classes (1,005 classes improved by $\geq 1 $ percentage point, see Section~\ref{subsec:analysis_improvement}), it can be detrimental to others. Examples are listed in Table~\ref{tab:chebi_worse_performance}.

The degradation in classification performance for certain classes may be attributed to the forced inclusion of motif-level features/nodes, which alters the message-passing hierarchy or distorts the molecular structure by introducing additional nodes, potentially introducing an unwanted bias. Notably, \textbf{215 out of the 283} classes exhibiting performance degradation (approximately 76.0\%) have \textbf{no associated SMILES}~\cite{weininger1988smiles} \textbf{representation}. The absence of SMILES representations indicates that these classes are not explicitly defined by a specific molecular substructure, limiting the relevance of the additional motif-level information introduced through FG nodes. This observation suggests that incorporating additional structural information may be less beneficial, or even negatively affect classification performance, for classes whose definitions are not directly associated with identifiable molecular substructures.

Another possible reason is the inability of the functional group detection algorithm to recognize certain groups, which consequently results in assigning those atoms the dummy label `NO\_FG' (see Section~\ref{subsec:fg_algo}). This generic token provides no discriminative information to the model. During training, the model may inadvertently learn to associate this token with a particular subset of classes, especially if molecules within those classes contain a higher number of unrecognized functional groups, leading to more frequent occurrences of this token. As a result, the presence of this token in molecules belonging to other classes, particularly when it replaces critical unrecognized functional groups, can mislead the model during inference.

\begin{figure}[h!]
    \centering
    
    \begin{subfigure}[t]{0.40\linewidth}
        \centering
        \includegraphics[width=\linewidth]{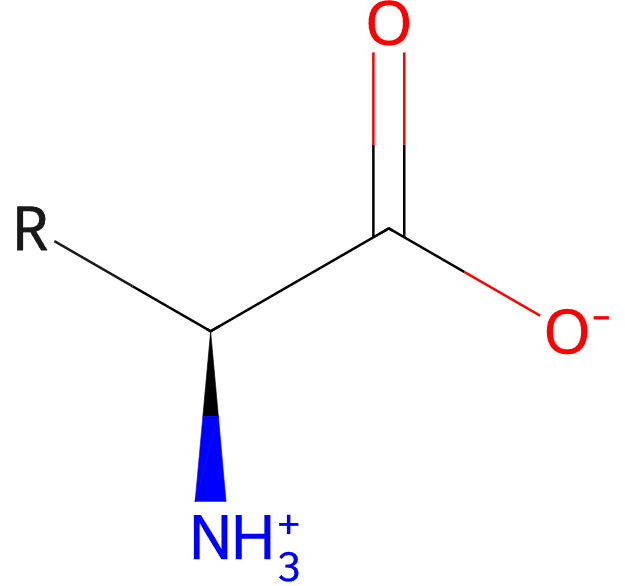}
        \caption{Molecular graph}
        \label{fig:chebi_59869_mol}

    \end{subfigure}
    \hspace{0.03\linewidth}
    \begin{subfigure}[t]{0.55\linewidth}
        \centering
        \includegraphics[width=\linewidth]{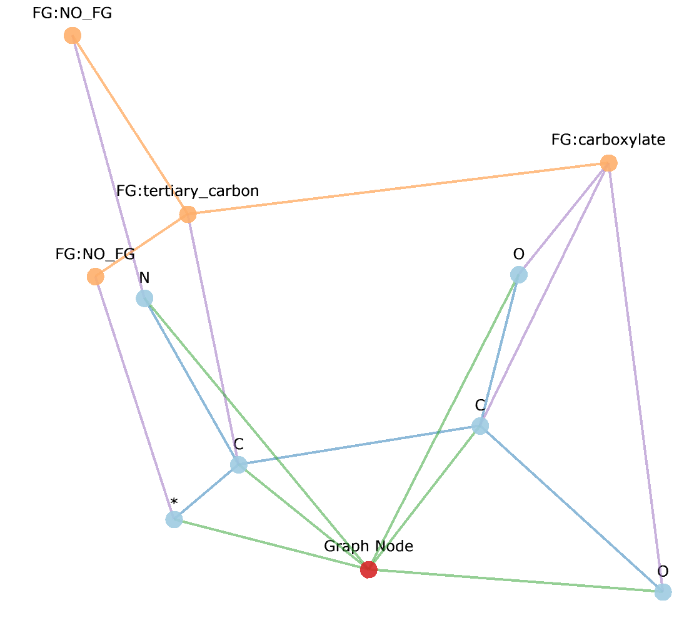}
        \caption{Augmented graph}
        \label{fig:chebi_59869_aug}
    \end{subfigure}
    
    \caption{Molecular graph for \textit{L-$\alpha$-amino acid zwitterion} and the corresponding augmented graph.}
    \label{fig:chebi_59869}
\end{figure}

For instance, consider the class \textit{L-$\alpha$-amino acid zwitterion} from Table~\ref{tab:chebi_worse_performance}.  The (incomplete) molecule representation of this class is used as one of the positive examples (see Figure~\ref{fig:chebi_59869}). 
Our augmented model completely fails to predict this class, resulting in an F1 score of zero (TP = 0, FP = 3, FN = 10), whereas the baseline yields an F1 score of 0.24 (TP = 3, FP = 12, FN = 7) on the same class. Examining the molecular representation, one sees two functional groups: a \textbf{carboxylate group ($\text{-COO}^-$)} and an \textbf{amine group ($\text{-NH}_3^+$)}, along with the $\boldsymbol{\alpha}$-\textbf{carbon}, which serves as the central bridging atom connecting both functional groups, and the `\textbf{R}' placeholder. From the augmented graph, we observe that the amine group is not recognized and is labeled with the generic token `NO\_FG'. The same issue appears in all positive samples of this class in the test set. Since the amine group is crucial for identifying amino acid zwitterions, this might explain why the augmented GNN underperformed on this class.
 

\section{Conclusion}\label{sec13}\label{sec:conclusion}

Data-driven machine learning models are widely adopted in the chemical domain, enabling the learning of distinctive and implicit feature knowledge for various tasks. Graph Neural Networks (GNNs) have gained significant traction for chemical molecules, demonstrating a superior ability to capture structural information and learn enriched representations for downstream tasks. This study validates the hypothesis that explicitly exposing the implicit knowledge of important molecular substructures, such as \textbf{functional groups and rings}, by \textbf{augmenting the molecular graph with artificial nodes} representing these structures, leads to a measurable improvement in classification performance on the ChEBI ontology task and competitive performance on MoleculeNet classification tasks, particularly in scenarios without pretraining.

The experimental results further demonstrate that the following methodological enhancements yield superior classification performance for our ontology-based molecular classification task:
\begin{itemize}[noitemsep]
    \item \textbf{Optimal Augmentation Strategy}: The \textbf{GwA+FGwA+E} configuration achieves better performance than alternative augmentation strategies. This suggests that directly connecting the graph-level node to atom nodes, rather than routing these connections through an intermediate motif layer, while maintaining a separate hierarchy of FG nodes connected to atoms, provides the most effective augmentation strategy.
    \item \textbf{Feature Initialization}: Adding a rich set of node-type-specific chemical properties as initialization values for the artificial nodes further improves the model's classification accuracy by embedding relevant domain knowledge directly into the graph features.
    \item \textbf{Node-type-based Readout}: Separating the learned representations from the transformed graph by node type and then performing pooling on each component before concatenation yields better overall results, potentially mitigating the dilution of motif-level features and letting the model select important features from each hierarchy level. 
    \item \textbf{Architecture Comparison}: We provide a comparative analysis of popular GNN architectures (GINE, R-GGCN, GAT, GATv2-Constrained, GATv2) for the ChEBI classification task. Based on the macro-F1 score computed on the validation set, we can conclude that \textbf{GATv2} is the best-performing model among the aforementioned architectures both with and without the proposed augmented molecule representation. 
\end{itemize}

Finally, a detailed \textbf{class-wise analysis} confirms that the augmentation strategy significantly improves the prediction performance for a majority of classes, particularly those structurally defined by the introduced functional group motifs.

\subsection{Future Work}
\label{sec:futurework}

To conclude, the final section of this work outlines potential areas for future work.

\begin{itemize}[noitemsep]
\item \textbf{Edge Feature Transformation}: A common limitation of standard GNN architectures is the static nature of edge features, which are only used to enrich node embeddings and are not transformed during message passing. Future work could adopt the extended message passing framework outlined in \cite{battaglia2018relational} to accommodate the transformation of edge representations at each layer. To effectively integrate edge features into the message passing process, a promising starting point is to investigate the modified \textbf{GatedGCN-E} and \textbf{GAT-E} architectures proposed in \cite{dwivedi2023benchmarking}, which accommodate the transformation of edge features. This is crucial for our augmented graph, as it could enable the model to learn much richer embeddings for edges, helping to better distinguish between the four types of connections: atom bonds, atom-FG links, FG-FG links, and links connecting to the graph node. This capability is vital for capturing interaction-specific information between connected nodes.

\item \textbf{Attention-Based Graph Pooling}: We propose exploring alternative graph pooling approaches based on an \textbf{attention framework}. Instead of simple aggregation (summation/concatenation), attention could be applied before aggregating transformed node embeddings into a single vector for each node type (Atom, FG, Graph). This would allow the model to weight the importance of each individual node's representation for the final classification task, effectively helping to further rule out irrelevant features at the motif and atom levels. Inspiration for extending this feature-wise transformation approach can be drawn from literature on attention-based pooling \cite{Morris2022} and related feature-wise transformation methods \cite{dumoulin2018feature-wise}.


\end{itemize}









\section*{Declarations}

\subsection{Availability of Data and Materials}
Supplementary data is available at \url{https://zenodo.org/records/25629941}. 

\noindent The following repositories were used in this work:
\begin{itemize}
    \item \verb|chebai-graph| (\url{https://github.com/ChEB-AI/python-chebai-graph}, v1.3.0) - DL library used to train and evaluate to GNNs models.

    \item \verb|chebai| (\url{https://github.com/ChEB-AI/python-chebai}, v1.5.0) - Base DL required library for chebai-graph, which contain common utilities for supporting training, evaluation and pre-processing data pipelines for ChEBI and MoleculeNet datasets. This library is also used to train and evaluate ELECTRA model (chebifier).

    \item \verb|HiMol| (\url{https://github.com/sfluegel05/HiMol/}) - Fork repository  of \url{https://github.com/ZangXuan/HiMol} with additional scripts to evaluate on ChEBI and MoleculeNet datasets.
\end{itemize}

\subsection{Competing Interests}
The authors have no relevant financial or non-financial interests to disclose.

\subsection{Funding}
This work has been funded by the Deutsche Forschungsgemeinschaft (DFG, German Research Foundation) -- 522907718 and 456666331.

\subsection{Author contributions}

Conceptualisation: AGK, FN; Methodology: AGK, SF; Formal analysis and investigation: AGK; Software: AGK, SF; Writing -- original draft preparation: AGK; Writing -- review and editing: AGK, SF, TM, FN; Funding acquisition: TM; Supervision: SF, FN, TM .

\subsection{Acknowledgements}
Not applicable.

\begin{appendices}

\section{}

\subsection{Procedure for rule-based FG detection}\label{appendix:procedure_rule}
The context-specific rules of the FG identification algorithm from \cite{nguyen2024farm} allow for a more chemically meaningful, functional group-aware fragmentation of the molecules. With its extensive set of rules, the algorithm is able to \textbf{accurately} detect \textbf{101 common non-ring functional groups}. 

To illustrate a subset of the rule-based procedure, consider the identification of the carboxyl functional group in the salicylic acid molecule. To identify carbon atoms belonging to carboxyl-related functional groups, each carbon atom is analyzed based on its neighboring atoms and bond characteristics. Specifically, carbon atoms with two oxygen neighbors and no directly bonded hydrogen are examined. For each such carbon, the bonding patterns to neighboring oxygen atoms are evaluated according to the following conditions: 
\begin{enumerate}[label=(\roman*), noitemsep]
    \item presence of a double bond to a neutral oxygen atom which is not part of any ring
    \item presence of a single bond to a negatively charged oxygen atom which is not part of any ring
    \item presence of a single bond to a neutral hydroxyl oxygen atom which is not part of a ring
    \item presence of a single bond to a neutral non-hydroxyl oxygen atom  not previously assigned as part of a carbamate group
\end{enumerate}

Based on these combinations, functional groups are assigned to the carbon atoms and their relevant neighbors as follows:
\noindent If conditions (i) and (ii) are satisfied, the atoms are labeled as \textbf{carboxylate}.
If (i) and (iii) are satisfied, they are labeled as \textbf{carboxyl}. Other analogous conditions and rules are also applied for other carbon--oxygen bonding arrangements.

\subsection{F1 scores for MoleculeNet classification datasets}
\label{f1_moleculenet}

Table~\ref{tab:f1_moleculenet} compares the F1 scores of our approach and HiMol, with and without pretraining. We report binary F1 for BACE and BBBP, which are binary classification datasets; therefore, the distinction between micro-F1 and macro-F1 does not apply. For the remaining multi-label classification datasets (SIDER, ClinTox, Tox21, and ToxCast), we report both macro-F1 and micro-F1.

\begin{table*}[h]
\centering

\begin{tabular}{llcccc}
\toprule
\textbf{Dataset} & \textbf{Metric}
& \multicolumn{2}{c}{\textbf{w/ Pretraining}}
& \multicolumn{2}{c}{\textbf{w/o Pretraining}} \\
\cmidrule(lr){3-4} \cmidrule(lr){5-6}
& & \textbf{HiMol} & \textbf{Ours}
& \textbf{HiMol} & \textbf{Ours} \\
\midrule

BACE & Binary F1
& $\mathbf{0.6955} {\scriptstyle \pm 0.0243}$
& $0.6533 {\scriptstyle \pm 0.0939}$
& $0.6102 {\scriptstyle \pm 0.0379}$
& $\mathbf{0.6987} {\scriptstyle \pm 0.0319}$ \\

BBBP & Binary F1
& $0.7080 {\scriptstyle \pm 0.0161}$
& $\mathbf{0.7234} {\scriptstyle \pm 0.0176}$
& $0.6811 {\scriptstyle \pm 0.0167}$
& $\mathbf{0.7296} {\scriptstyle \pm 0.0109}$ \\

\midrule

SIDER & Macro-F1
& $\mathbf{0.6247} {\scriptstyle \pm 0.0088}$
& $0.6199 {\scriptstyle \pm 0.0144}$
& $0.6084 {\scriptstyle \pm 0.0216}$
& $\mathbf{0.6436} {\scriptstyle \pm 0.0139}$ \\

ClinTox & Macro-F1
& $0.5276 {\scriptstyle \pm 0.0876}$
& $\mathbf{0.6694} {\scriptstyle \pm 0.0269}$
& $0.4789 {\scriptstyle \pm 0.0000}$
& $\mathbf{0.5968} {\scriptstyle \pm 0.0347}$ \\

Tox21 & Macro-F1
& $\mathbf{0.4477} {\scriptstyle \pm 0.0166}$
& $0.3580 {\scriptstyle \pm 0.0104}$
& $0.3746 {\scriptstyle \pm 0.0194}$
& $\mathbf{0.3851} {\scriptstyle \pm 0.0004}$ \\

ToxCast & Macro-F1
& $0.2969 {\scriptstyle \pm 0.0062}$
& $0.3241 {\scriptstyle \pm 0.0062}$
& $0.2205 {\scriptstyle \pm 0.0097}$
& $\mathbf{0.3701} {\scriptstyle \pm 0.0038}$ \\

\midrule

SIDER & Micro-F1
& $\mathbf{0.8099} {\scriptstyle \pm 0.0012}$
& $0.7912 {\scriptstyle \pm 0.0160}$
& $\mathbf{0.8033} {\scriptstyle \pm 0.0133}$
& $0.7737 {\scriptstyle \pm 0.0103}$ \\

ClinTox & Micro-F1
& $0.9042 {\scriptstyle \pm 0.0173}$
& $0.9015 {\scriptstyle \pm 0.0149}$
& $\mathbf{0.9189} {\scriptstyle \pm 0.0000}$
& $0.7594 {\scriptstyle \pm 0.0573}$ \\

Tox21 & Micro-F1
& $\mathbf{0.5111} {\scriptstyle \pm 0.0080}$
& $0.4199 {\scriptstyle \pm 0.0076}$
& $\mathbf{0.4379} {\scriptstyle \pm 0.0209}$
& $0.4169 {\scriptstyle \pm 0.0017}$ \\

ToxCast & Micro-F1
& $0.4143 {\scriptstyle \pm 0.0101}$
& $\mathbf{0.4509} {\scriptstyle \pm 0.0080}$
& $0.3063 {\scriptstyle \pm 0.0123}$
& $\mathbf{0.4284} {\scriptstyle \pm 0.0152}$ \\

\bottomrule
\end{tabular}
\caption{Test F1 performance on MoleculeNet benchmark datasets with and without pretraining.}
\label{tab:f1_moleculenet}
\end{table*}

\begin{table*}[h]
\centering
\begin{tabular}{llcc}
\toprule
\textbf{Dataset} & \textbf{Metric}
& \textbf{HiMol} & \textbf{Ours} \\
\midrule

BACE & Binary F1
& $\mathbf{0.6102} {\scriptstyle \pm 0.0379}$
& $0.5752 {\scriptstyle \pm 0.0387}$ \\

BBBP & Binary F1
& $0.6811 {\scriptstyle \pm 0.0167}$
& $\mathbf{0.7109} {\scriptstyle \pm 0.0243}$ \\

\midrule

SIDER & Macro-F1
& $0.6084 {\scriptstyle \pm 0.0216}$
& $\mathbf{0.6512} {\scriptstyle \pm 0.0202}$ \\

ClinTox & Macro-F1
& $0.4789 {\scriptstyle \pm 0.0000}$
& $\mathbf{0.6824} {\scriptstyle \pm 0.0412}$ \\

Tox21 & Macro-F1
& $0.3746 {\scriptstyle \pm 0.0194}$
& $\mathbf{0.4368} {\scriptstyle \pm 0.0523}$ \\

ToxCast & Macro-F1
& $0.2205 {\scriptstyle \pm 0.0097}$
& $\mathbf{0.3194} {\scriptstyle \pm 0.0044}$ \\

\midrule

SIDER & Micro-F1
& $0.8033 {\scriptstyle \pm 0.0133}$
& $\mathbf{0.8120} {\scriptstyle \pm 0.0040}$ \\

ClinTox & Micro-F1
& $\mathbf{0.9189} {\scriptstyle \pm 0.0000}$
& $0.8964 {\scriptstyle \pm 0.0178}$ \\

Tox21 & Micro-F1
& $0.4379 {\scriptstyle \pm 0.0209}$
& $\mathbf{0.4922} {\scriptstyle \pm 0.0278}$ \\

ToxCast & Micro-F1
& $0.3063 {\scriptstyle \pm 0.0123}$
& $\mathbf{0.4505} {\scriptstyle \pm 0.0027}$ \\

\bottomrule
\end{tabular}

\caption{F1-score comparison of our approach and HiMol without pretraining, with comparable model size and the same classification head. Binary F1 is reported for BACE and BBBP, while both macro-F1 and micro-F1 are reported for the remaining datasets.}
\label{tab:f1_moleculenet_without_msp_with_same_model_size}
\end{table*}

\section{}

\subsection{Hyperparameters}\label{sec:hyperparams}
To run all the experiments related to this paper, we used python version 3.10 and DeepChem version 2.8.0 for MoleculeNet benchmarks. All other hyperparameters are listed in following subsections. 

\subsubsection{Model Hyperparameters}
\label{subsec:model_hyperparmas}

This subsection details the hyperparameters used for GNN models in our study. 
\noindent After the message passing layers defined in Table~\ref{tab:layerwiseGNNarchitect}, the final node embeddings are processed by a single linear layer for classification.

\begin{itemize}
    \item \textbf{Standard Pooling (Summation)}: The output channels (512) serve as the input size for the linear layer.
    \item \textbf{AAPool}: As discussed in Section~\ref{subsec:ablation_pooling}, the pooled output is $2 \times 512 = 1024$.
    \item \textbf{AMGPool}: As discussed in Section~\ref{sec:graph_pool}, the pooled output is $3 \times 512 = 1536$.
\end{itemize}

The classification linear layer maps the pooled graph vector to the number of classes. Given that our dataset has 1509 classes (Subsection~\ref{subsec:datahyperparams}), the output size of this linear layer is 1509.

\noindent \textit{Note:} For the GAT architecture, we employ \textbf{8} attention heads to enhance expressiveness.

\subsubsection{Data Hyperparameters}
\label{subsec:datahyperparams}

For creating and pre-processing the  ChEBI data, the hyperparameters mentioned in Table~\ref{tab:data_hyperparams} were used. 

\begin{table}[h!]
\centering 

\begin{minipage}[t]{0.48\textwidth}
\centering
\resizebox{\linewidth}{!}{%
    \begin{tabular}{|l|l|}
        \hline
        \rowcolor{gray!20}\textbf{Parameter} & \textbf{Value / Description} \\ \hline
        ChEBI version & 252 \\ \hline
        Class selection threshold & Classes with at least 50 members \\ \hline
        Dataset split & Test: 10\% \quad Validation: 5\% \\ \hline
    \end{tabular}%
}
\vspace{0.5em}
\captionof{table}{Data hyperparameters used in the experiments.}
\label{tab:data_hyperparams}
\end{minipage}
\hfill
\begin{minipage}[t]{0.48\textwidth}
\centering
\resizebox{\linewidth}{!}{%
    \begin{tabular}{|l|l|}
        \hline
        \rowcolor{gray!20}\textbf{Parameter} & \textbf{Value / Description} \\ \hline
        Optimizer & Adamax \\ \hline
        Learning rate & 0.002 \\ \hline
        Number of epochs & 200 \\ \hline
        Batch size & 64 \\ \hline
        Loss function & Binary Cross-Entropy (BCE) \\ \hline
    \end{tabular}%
}
\vspace{0.5em}
\captionof{table}{Training setup and hyperparameters.}
\label{tab:training_setup}
\end{minipage}

\end{table}
    
With the hyperparameters listed in Table~\ref{tab:data_hyperparams}, we obtain \textbf{1,509} classes for our multi-label classification task on the ChEBI ontology.

\subsubsection{Training Setup}
\label{subsec:training_setup}

For training our methods on the ChEBI task, we use the hyperparameters mentioned in Table~\ref{tab:training_setup}.

\subsection{Properties}
\label{app:properties}

Each component of a graph, i.e., nodes and edges, can have certain features associated with it. These features need to be initialized before being input to the GNN model. The initialization can be done in several ways: features can be randomly initialized, set to zero, or assigned based on known prior properties of atoms, edges, or node types. 

In our augmented molecular graph, we initialize these properties as follows:

\begin{itemize}[noitemsep]

\item \textbf{Properties Common to All Node Types}
    \begin{itemize}[noitemsep]
        \item \textbf{Node Level}: A categorical feature that distinguishes the nature of the node in the graph, specifically identifying whether it is an atom node (atom\_node\_lvl), a functional group (FG) node (fg\_node\_lvl), or a graph node (graph\_node\_lvl).
    \end{itemize}
\item \textbf{Atom Node Properties}
    \begin{itemize}[noitemsep]
        \item \textbf{Atom Aromaticity}: A boolean value indicating whether the atom is aromatic. (Corresponds to Atom.GetIsAromatic in RDKit \cite{landrum2013rdkit}).
        
        \item \textbf{Atom Charge}: The formal electrical charge assigned to the atom. (Corresponds to Atom.GetFormalCharge in RDKit).
        
        \item \textbf{Atom Hybridization}: The hybridization state of the atom (e.g., sp3, sp2, sp). (Corresponds to Atom.GetHybridization in RDKit).
        
        \item \textbf{Atom NumHs}: The total count of hydrogen atoms chemically bonded to the atom. (Corresponds to Atom.GetTotalNumHs in RDKit).
        
        \item \textbf{Atom Type}: The atomic number uniquely identifying the element of the atom. (Corresponds to Atom.GetAtomicNum in RDKit).
        
        \item \textbf{Number of Atom Bonds}: The number of bonds connected to the atom (i.e., its degree in the molecular graph). (Corresponds to Atom.GetDegree in RDKit).
    \end{itemize}
    
\item \textbf{Functional Group Node Properties}
    \begin{itemize}[noitemsep]
        \item \textbf{FG Type}:
        This categorical feature represents the specific type of functional group identified by the algorithm described in Section~\ref{subsec:fg_algo}. The total vocabulary size of functional groups extracted is 160 tokens, which breaks down as:
        \begin{enumerate}[noitemsep]
            \item 63 tokens related to ring structures.
            \item 95 tokens related to non-ring functional groups 
            \item 2 special tokens: graph\_fg (for the global graph node) and NO\_FG (for atoms not assigned to any standard functional group).
        \end{enumerate}
        The list of identified functional can be found here: \url{https://github.com/ChEB-AI/python-chebai-graph/tree/dev/chebai_graph/preprocessing/bin/_shared/AtomFunctionalGroup/indices_one_hot.txt}        

        \item \textbf{IsHydrogenBondDonorFG}: A boolean flag indicating whether the functional group acts as a hydrogen bond donor. (For more detailed information, see Appendix C of \cite{nguyen2024farm}).
        
        \item \textbf{IsHydrogenBondAcceptorFG}: A boolean flag indicating whether the functional group acts as a hydrogen bond acceptor. (For more detailed information, see Appendix C of \cite{nguyen2024farm}).
        
        \item \textbf{IsFGAlkyl}: A boolean value indicating whether the functional group is classified as alkyl. This is determined programmatically by removing all non-alkyl-defining characters from the functional group's fragment SMILES string using the regular expression substitution: \\ \verb|re.sub(r"[CH\-\(\)\[\]/\\@]", "", fg_smiles)|. \\
        If the resulting string is empty, the fragment is considered alkyl.
        
    \end{itemize}
\item  \textbf{\textit{Graph Node Properties}}
    \begin{itemize}[noitemsep]

        \item \textbf{RDKit2DNormalized}: This feature provides 200 standardized \textbf{molecule-level properties} (descriptors) related to the entire molecular structure, such as molecular weight and the count of aromatic rings. A complete list of these 200 properties can be found at: \url{https://github.com/bp-kelley/descriptastorus/blob/master/docs/NormalizedDescriptors.md}
    \end{itemize}

\item \textbf{\textit{Edge Properties}}: 

    \begin{itemize}[noitemsep]
        \item \textbf{Edge Level}: A categorical property used to discriminate the type of connection in the augmented graph: a bond between two atom nodes ($\mathtt{within\_atoms\_lvl}$), a connection between an atom and a functional group (FG) node ($\mathtt{atom\_fg\_lvl}$), an edge between two functional group nodes ($\mathtt{within\_fg\_lvl}$), or a connection to the graph node ($\mathtt{to\_graphNode\_lvl}$).
        \item \textbf{BondAromaticity}: A boolean flag indicating whether the edge is an aromatic bond. (Corresponds to $\mathtt{Bond.GetIsAromatic}$ in RDKit). This property defaults to $0$ for all edges that are not actual chemical bonds between atoms.
        \item \textbf{BondInRing}: A boolean flag indicating whether the bond is part of any ring structure. (Corresponds to $\mathtt{Bond.IsInRing}$ in RDKit). This property defaults to $0$ for all non-bond edges.
        \item \textbf{BondType}: The type of the chemical bond (i.e., single, double, triple, aromatic, or unspecified). (Corresponds to $\mathtt{Bond.GetBondType}$ in RDKit). This property defaults to a vector of $0$ for all edges that are not chemical bonds between atoms.
    \end{itemize}
    
\end{itemize}




\end{appendices}


\bibliography{sn-bibliography}

@article{nguyen2024farm,
  title={{FARM}: Functional Group-Aware Representations for Small Molecules},
  author={Thao Nguyen and Kuan-Hao Huang and Ge Liu and Martin D. Burke and Ying Diao and Heng Ji},
  journal={arXiv preprint arXiv:2410.02082},
  year={2024}
}

@article{sanchez-lengeling2021a,
  author = {Sanchez-Lengeling, Benjamin and Reif, Emily and Pearce, Adam and Wiltschko, Alexander B.},
  title = {A Gentle Introduction to Graph Neural Networks},
  journal = {Distill},
  year = {2021},
  note = {https://distill.pub/2021/gnn-intro},
  doi = {10.23915/distill.00033}
}

@article{glauer2024chebifier,
  title={Chebifier: automating semantic classification in ChEBI to accelerate data-driven discovery},
  author={Glauer, Martin and Neuhaus, Fabian and Fl{\"u}gel, Simon and Wosny, Marie and Mossakowski, Till and Memariani, Adel and Schwerdt, Johannes and Hastings, Janna},
  journal={Digital Discovery},
  volume={3},
  number={5},
  pages={896--907},
  year={2024},
  publisher={Royal Society of Chemistry}
}

@inproceedings{gilmer2017neural,
  title={Neural message passing for quantum chemistry},
  author={Gilmer, Justin and Schoenholz, Samuel S and Riley, Patrick F and Vinyals, Oriol and Dahl, George E},
  booktitle={International conference on machine learning},
  pages={1263--1272},
  year={2017},
  organization={Pmlr}
}

@article{chen2019graph,
  title={Graph networks as a universal machine learning framework for molecules and crystals},
  author={Chen, Chi and Ye, Weike and Zuo, Yunxing and Zheng, Chen and Ong, Shyue Ping},
  journal={Chemistry of Materials},
  volume={31},
  number={9},
  pages={3564--3572},
  year={2019},
  publisher={ACS Publications}
}

@article{weininger1988smiles,
  title={SMILES, a chemical language and information system. 1. Introduction to methodology and encoding rules},
  author={Weininger, David},
  journal={Journal of chemical information and computer sciences},
  volume={28},
  number={1},
  pages={31--36},
  year={1988},
  publisher={ACS Publications}
}

@article{pope2018discovering,
  title={Discovering molecular functional groups using graph convolutional neural networks},
  author={Pope, Phillip and Kolouri, Soheil and Rostrami, Mohammad and Martin, Charles and Hoffmann, Heiko},
  journal={arXiv preprint arXiv:1812.00265},
  year={2018}
}

@article{battaglia2018relational,
  title={Relational inductive biases, deep learning, and graph networks},
  author={Battaglia, Peter W and Hamrick, Jessica B and Bapst, Victor and Sanchez-Gonzalez, Alvaro and Zambaldi, Vinicius and Malinowski, Mateusz and Tacchetti, Andrea and Raposo, David and Santoro, Adam and Faulkner, Ryan and others},
  journal={arXiv preprint arXiv:1806.01261},
  year={2018}
}

@article{dumoulin2018feature-wise,
  author = {Dumoulin, Vincent and Perez, Ethan and Schucher, Nathan and Strub, Florian and Vries, Harm de and Courville, Aaron and Bengio, Yoshua},
  title = {Feature-wise transformations},
  journal = {Distill},
  year = {2018},
  doi = {10.23915/distill.00011}
}

@Inbook{Bishop2024,
author="Bishop, Christopher M.
and Bishop, Hugh",
title="Graph Neural Networks",
bookTitle="Deep Learning: Foundations and Concepts ",
year="2024",
publisher="Springer International Publishing",
address="Cham",
pages="407--427",
isbn="978-3-031-45468-4",
doi="10.1007/978-3-031-45468-4_13",
}

@article{alon2020bottleneck,
  title={On the bottleneck of graph neural networks and its practical implications},
  author={Alon, Uri and Yahav, Eran},
  journal={arXiv preprint arXiv:2006.05205},
  year={2020}
}

@article{ji2022relmole,
  title={ReLMole: molecular representation learning based on two-level graph similarities},
  author={Ji, Zewei and Shi, Runhan and Lu, Jiarui and Li, Fang and Yang, Yang},
  journal={Journal of Chemical Information and Modeling},
  volume={62},
  number={22},
  pages={5361--5372},
  year={2022},
  publisher={ACS Publications}
}

@article{han2023himgnn,
  title={HimGNN: a novel hierarchical molecular graph representation learning framework for property prediction},
  author={Han, Shen and Fu, Haitao and Wu, Yuyang and Zhao, Ganglan and Song, Zhenyu and Huang, Feng and Zhang, Zhongfei and Liu, Shichao and Zhang, Wen},
  journal={Briefings in Bioinformatics},
  volume={24},
  number={5},
  year={2023},
  publisher={Oxford Academic}
}

@article{fang2023knowledge,
  title={Knowledge graph-enhanced molecular contrastive learning with functional prompt},
  author={Fang, Yin and Zhang, Qiang and Zhang, Ningyu and Chen, Zhuo and Zhuang, Xiang and Shao, Xin and Fan, Xiaohui and Chen, Huajun},
  journal={Nature Machine Intelligence},
  volume={5},
  number={5},
  pages={542--553},
  year={2023},
  publisher={Nature Publishing Group UK London}
}

@inproceedings{yu2022molecular,
  title={Molecular representation learning via heterogeneous motif graph neural networks},
  author={Yu, Zhaoning and Gao, Hongyang},
  booktitle={International conference on machine learning},
  pages={25581--25594},
  year={2022},
  organization={PMLR}
}

@inproceedings{wu2023molformer,
  title={Molformer: Motif-based transformer on 3d heterogeneous molecular graphs},
  author={Wu, Fang and Radev, Dragomir and Li, Stan Z},
  booktitle={Proceedings of the AAAI Conference on Artificial Intelligence},
  volume={37},
  number={4},
  pages={5312--5320},
  year={2023}
}

@article{zhang2024hierarchical,
  title={A hierarchical graph neural network framework for predicting protein-protein interaction modulators with functional group information and hypergraph structure},
  author={Zhang, Zitong and Zhao, Lingling and Wang, Junjie and Wang, Chunyu},
  journal={IEEE Journal of Biomedical and Health Informatics},
  volume={28},
  number={7},
  pages={4295--4305},
  year={2024},
  publisher={IEEE}
}

@article{zang2023hierarchical,
  title={Hierarchical molecular graph self-supervised learning for property prediction},
  author={Zang, Xuan and Zhao, Xianbing and Tang, Buzhou},
  journal={Communications Chemistry},
  volume={6},
  number={1},
  pages={34},
  year={2023},
  publisher={Nature Publishing Group UK London}
}

@article{landrum2013rdkit,
  title={Rdkit documentation},
  author={Landrum, Greg},
  journal={Release},
  volume={1},
  number={1-79},
  pages={4},
  year={2013}
}

@article{zhang2021motif,
  title={Motif-based graph self-supervised learning for molecular property prediction},
  author={Zhang, Zaixi and Liu, Qi and Wang, Hao and Lu, Chengqiang and Lee, Chee-Kong},
  journal={Advances in Neural Information Processing Systems},
  volume={34},
  pages={15870--15882},
  year={2021}
}

@article{degen2008art,
  title={On the art of compiling and using'drug-like'chemical fragment spaces},
  author={Degen, Jorg and Wegscheid-Gerlach, Christof and Zaliani, Andrea and Rarey, Matthias},
  journal={ChemMedChem},
  volume={3},
  number={10},
  pages={1503},
  year={2008}
}

@article{velivckovic2017graph,
  title={Graph attention networks},
  author={Veli{\v{c}}kovi{\'c}, Petar and Cucurull, Guillem and Casanova, Arantxa and Romero, Adriana and Lio, Pietro and Bengio, Yoshua},
  journal={arXiv preprint arXiv:1710.10903},
  year={2017}
}

@article{brody2021attentive,
  title={How attentive are graph attention networks?},
  author={Brody, Shaked and Alon, Uri and Yahav, Eran},
  journal={arXiv preprint arXiv:2105.14491},
  year={2021}
}

@article{bresson2017residual,
  title={Residual gated graph convnets},
  author={Bresson, Xavier and Laurent, Thomas},
  journal={arXiv preprint arXiv:1711.07553},
  year={2017}
}

@Inbook{Morris2022,
author="Morris, Christopher",
editor="Wu, Lingfei
and Cui, Peng
and Pei, Jian
and Zhao, Liang",
title="Graph Neural Networks: Graph Classification",
bookTitle="Graph Neural Networks: Foundations, Frontiers, and Applications",
year="2022",
publisher="Springer Nature Singapore",
address="Singapore",
pages="179--193",
isbn="978-981-16-6054-2",
doi="10.1007/978-981-16-6054-2_9"
}

@article{dwivedi2023benchmarking,
  title={Benchmarking graph neural networks},
  author={Dwivedi, Vijay Prakash and Joshi, Chaitanya K and Luu, Anh Tuan and Laurent, Thomas and Bengio, Yoshua and Bresson, Xavier},
  journal={Journal of Machine Learning Research},
  volume={24},
  number={43},
  pages={1--48},
  year={2023}
}

@article{hu2019strategies,
  title={Strategies for pre-training graph neural networks},
  author={Hu, Weihua and Liu, Bowen and Gomes, Joseph and Zitnik, Marinka and Liang, Percy and Pande, Vijay and Leskovec, Jure},
  journal={arXiv preprint arXiv:1905.12265},
  year={2019}
}

@article{wiederCompactReviewMolecular2020,
  title = {A Compact Review of Molecular Property Prediction with Graph Neural Networks},
  author = {Wieder, Oliver and Kohlbacher, Stefan and Kuenemann, Mélaine and Garon, Arthur and Ducrot, Pierre and Seidel, Thomas and Langer, Thierry},
  year = {2020},
  journal = {Drug Discovery Today: Technologies},
  shortjournal = {Drug Discov. Today Technol.},
  volume = {37},
  pages = {1--12},
  issn = {1740-6749},
  doi = {10.1016/j.ddtec.2020.11.009},
  url = {https://www.sciencedirect.com/science/article/pii/S1740674920300305},
  urldate = {2026-09-11}
}

@article{materDeepLearningChemistry2019,
  title = {Deep {{Learning}} in {{Chemistry}}},
  author = {Mater, Adam C. and Coote, Michelle L.},
  year = {2019},
  journal = {Journal of Chemical Information and Modeling},
  shortjournal = {J. Chem. Inf. Model.},
  volume = {59},
  number = {6},
  pages = {2545--2559},
  issn = {1549-9596},
  doi = {10.1021/acs.jcim.9b00266},
  url = {https://doi.org/10.1021/acs.jcim.9b00266},
  urldate = {2026-09-11}
}

@article{liDeepLearningMethods2022,
  title = {Deep Learning Methods for Molecular Representation and Property Prediction},
  author = {Li, Zhen and Jiang, Mingjian and Wang, Shuang and Zhang, Shugang},
  year = 2022,
  month = dec,
  journal = {Drug Discovery Today},
  volume = {27},
  number = {12},
  pages = {103373},
  issn = {1359-6446},
  doi = {10.1016/j.drudis.2022.103373},
  urldate = {2026-09-11}
}

@article{reiserGraphNeuralNetworks2022,
  title = {Graph Neural Networks for Materials Science and Chemistry},
  author = {Reiser, Patrick and Neubert, Marlen and Eberhard, André and Torresi, Luca and Zhou, Chen and Shao, Chen and Metni, Houssam and van Hoesel, Clint and Schopmans, Henrik and Sommer, Timo and Friederich, Pascal},
  year = {2022},
  journal = {Communications Materials},
  shortjournal = {Commun. Mater.},
  volume = {3},
  number = {1},
  pages = {93},
  publisher = {Nature Publishing Group},
  issn = {2662-4443},
  doi = {10.1038/s43246-022-00315-6},
  url = {https://www.nature.com/articles/s43246-022-00315-6},
  urldate = {2026-09-11},
  langid = {english}
}

@article{wu2018moleculenet,
  title={MoleculeNet: a benchmark for molecular machine learning},
  author={Wu, Zhenqin and Ramsundar, Bharath and Feinberg, Evan N and Gomes, Joseph and Geniesse, Caleb and Pappu, Aneesh S and Leswing, Karl and Pande, Vijay},
  journal={Chemical science},
  volume={9},
  number={2},
  pages={513--530},
  year={2018},
  publisher={The Royal Society of Chemistry}
}

@incollection{shapley1953value,
  title={A Value for n-Person Games},
  author={Shapley, Lloyd S.},
  booktitle={Contributions to the Theory of Games, Volume II},
  editor={Kuhn, Harold W. and Tucker, Albert W.},
  series={Annals of Mathematics Studies},
  volume={28},
  pages={307--317},
  year={1953},
  publisher={Princeton University Press},
  address={Princeton, NJ},
  doi={10.1515/9781400881970-018}
}

\end{document}